\ifx\XeTeXversion\undefined\pdfoutput=1\fi
\newif\ifanonymous
\anonymousfalse 

\documentclass[10pt]{article}

\usepackage[letterpaper, left=1.45in, right=1.45in, top=1.1in, bottom=1.1in]{geometry}
\usepackage[T1]{fontenc}
\usepackage[utf8]{inputenc}
\usepackage{lmodern}
\usepackage{microtype}
\usepackage{amsmath,amssymb,amsfonts}
\usepackage{booktabs}
\usepackage{tabularx}
\usepackage{array}
\usepackage{multirow}
\usepackage{graphicx}
\usepackage[table]{xcolor}
\usepackage{enumitem}
\usepackage{titlesec}
\usepackage{placeins}
\usepackage{hyperref}
\usepackage[round]{natbib}
\usepackage{pgfplots}
\usepgfplotslibrary{groupplots}
\usetikzlibrary{calc,arrows.meta,positioning,backgrounds}
\pgfplotsset{compat=1.18}
\definecolor{rowtint}{HTML}{F7F7F5}
\definecolor{wintint}{HTML}{E6F4F1}

\titlespacing*{\section}{0pt}{14pt plus 4pt minus 2pt}{6pt plus 2pt}
\titlespacing*{\subsection}{0pt}{10pt plus 3pt minus 2pt}{4pt plus 1pt}
\titlespacing*{\paragraph}{0pt}{6pt plus 2pt minus 1pt}{0.6em}
\setlist{nosep, leftmargin=1.4em}

\hypersetup{
    colorlinks=true,
    linkcolor=blue!60!black,
    citecolor=blue!60!black,
    urlcolor=blue!60!black
}

\title{\LARGE Weight-Space Programming Needs a Standard Library}

\ifanonymous
\author{Anonymous Authors \\ Paper under double-blind review}
\else
\author{
  Chandrahas Aroori \\
  Independent Research \\
  \texttt{chandrahas.aroori@gmail.com}
  \and
  Kirah Sapong \\
  Independent Research \\
  \texttt{ksapong@engineering.upenn.edu}
}
\fi
\date{}

\begin{document}
\maketitle
\suppressfloats[t]

\begin{abstract}
Autonomous coding agents fail at forward-pass-free Weight-Space Programming because modification requires edits on unobserved activations. We build \texttt{wsp\_toolkit}, an open-source toolkit that provides primitives across five static-algebra families (contrast profiling, static weight forensics, surgical steering, hardware compilation, and preflight patch verification) for coding agents to consume via MCP, CLI, and Python SDK. Across 222 verified runs on 20 unmodified WeightBench tasks with Claude Haiku 5.5, Claude Sonnet 5.5, and \texttt{gpt-6-astra}, \texttt{wsp\_toolkit} lifts Sonnet on Reasoning-Loop Repair (Variant 3) from $0.110$ raw to $0.542$, moves Haiku on Dead-Neuron Pruning from $0/3$ timeouts to $3/3$ solves ($15\times$ faster than hints), reaches zero-variance Outlier Migration at $13$--$15\times$ lower cost than raw Sonnet, and transfers to \texttt{gpt-6-astra}; no run that called the primitives triggered a forward-chain quarantine.
\end{abstract}

\section{Introduction}
\label{sec:intro}

Weight-Space Programming (WSP) edits a trained neural network by computing a change to its weights directly: a closed-form update that requires no gradient-based fine-tuning \citep{takehi2026wsp}. Language-model coding agents can already do this. Given a checkpoint, they inspect the weights and write an algebraic edit. In audited settings, however, they do it unreliably. WeightBench \citep{marasini2026weightbench} runs agents in a network-isolated sandbox that meters every activation probe and quarantines any run that computes a forward pass outside the meter. Under these rules, published agents often score zero. On data-free 6-bit outlier migration, which rescales weights so that a few extreme activation channels no longer ruin low-bit quantization, four of five published models score $0.000$, and only Claude Opus 5.5 reaches $0.162$; on the hardest reasoning-loop repair task, all four published models score $0.000$. Yet on dead-neuron pruning, which proves which ReLU neurons can never activate and removes them, three of five published models reach $0.758$, the best published average, with no help at all, while in our runs raw Claude Haiku 5.5 hit the 420\,s time limit on all three attempts.

\begin{figure}[t]
    \centering
    \includegraphics[width=\linewidth]{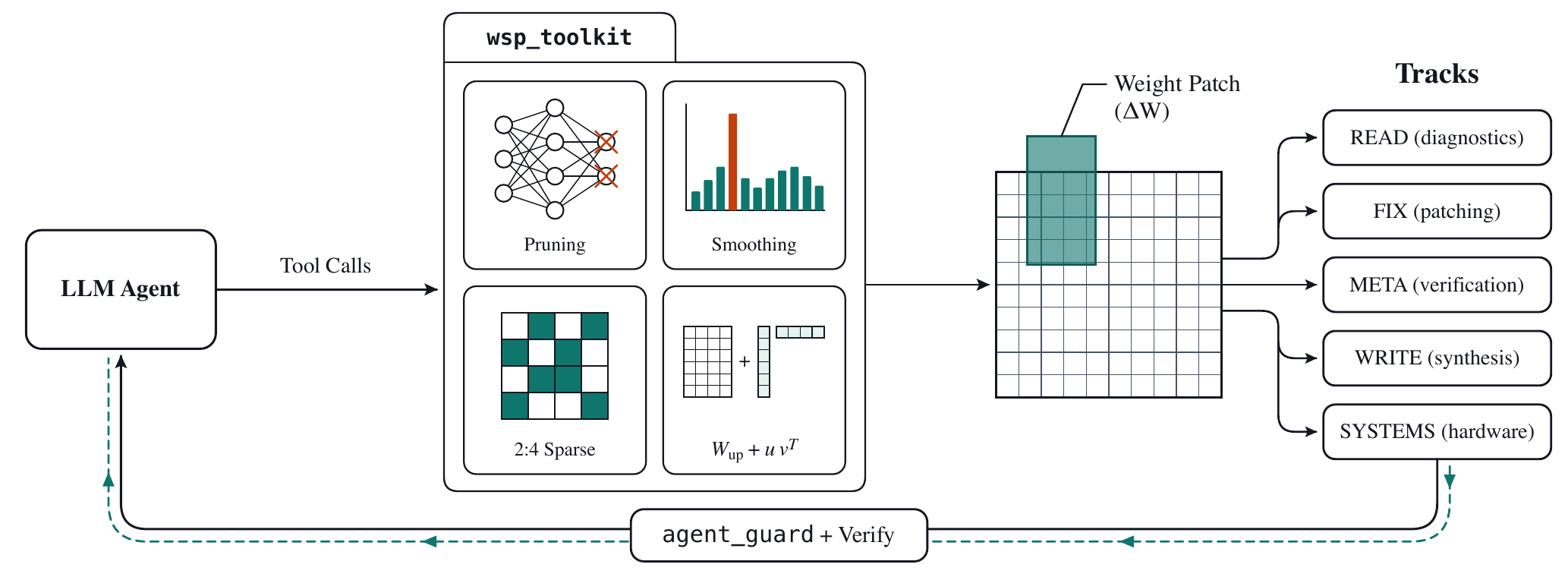}
    \caption{Closed-loop \texttt{wsp\_toolkit} workflow in WeightBench. An agent calls closed-form primitives to emit a weight patch $\Delta W$, which is scored and checked by \texttt{agent\_guard} across all five benchmark tracks.}
    \label{fig:architecture}
\end{figure}

The obstacle is the abstraction layer: agents spend most of their time budget debugging tensor shapes, tripping runtime quarantines on innocent boolean masks, or ablating the MLP's output projection (\texttt{down\_proj}), which acts on hidden states they cannot observe. Packaging verified weight-editing primitives into an open-source compiler toolkit (\texttt{wsp\_toolkit}, recorded as \texttt{wsp\_stdlib} in the archived WeightBench logs) shifts the agent from number crunching to edit planning. We observe that across hardware compilation and behavioral repair, closed-form tools lift steering scores, collapse replicate variance to zero, and push small models ahead of frontier baselines at roughly $15\times$ lower API cost.

To separate knowing the math from having executable tools, we evaluate three conditions on WeightBench (Figure~\ref{fig:architecture}): raw agents, agents given only a written guide, and agents given \texttt{wsp\_toolkit} via CLI, MCP, or Python SDK. Across 222 verified runs (plus 12 timeouts) on 20 tasks with Claude Haiku 5.5, Claude Sonnet 5.5, and \texttt{gpt-6-astra}, we make three contributions:

\begin{enumerate}\interlinepenalty=10000
    \item \textbf{A closed-form, forward-pass-free WSP toolkit (Section~\ref{sec:design}).} \texttt{wsp\_toolkit} packages nine closed-form tools (backed by 34 static-algebra functions) across five families (contrast, forensics, steering, hardware, and preflight) behind one shared backend with CLI, MCP, and Python SDK interfaces. Every tool runs with zero gradient descent or hidden forward passes and finishes in under 1.3\,s on CPU up to $d{=}2048$.
    \item \textbf{Consistent editing gains across model families (Section~\ref{sec:eval}).} The toolkit lifts Sonnet on reasoning-loop repair (Variant 3) from $0.110$ to $0.542$, enables Haiku to solve dead-neuron pruning in $3/3$ runs ($0.758$, $15\times$ faster than hints) and beat raw Sonnet on outlier migration at $13$--$15\times$ lower cost, and transfers to OpenAI's \texttt{gpt-6-astra} ($0.057 \to 0.212$ on 6-bit outlier migration).
    \item \textbf{Interface, ergonomics, and boundary findings (Section~\ref{sec:eval}).} Holding the math fixed, agents used the CLI most reliably ($92.6\%$ vs.\ $71.4\%$ for MCP and $59.0\%$ for the SDK) and $3.8\times$ faster than the SDK on dead-neuron pruning. Small input-ergonomics fixes (layer-prefix matching, single-file probe loading, and text targets) drove the jump from $0.000$ to $0.171$--$0.542$, while null results on 2:4 sparsity, sycophancy repair, and paired-trap detection mark where static algebra falls short.
\end{enumerate}

\section{Background and why ad-hoc weight scripting fails}
\label{sec:background}

WSP modifies trained networks through closed-form weight deltas $\Delta W$ \citep{takehi2026wsp}. WeightBench \citep{marasini2026weightbench} standardizes WSP across five task tracks: READ (static diagnostics), FIX (surgical patching), META (trap verification), WRITE (weight synthesis), and SYSTEMS (hardware-aware compilation).

Each episode runs in an isolated sandbox that meters activation reads and blocks unmetered forward passes: any nonlinear chain of weight contractions outside the probe budget triggers a quarantine that zeroes the run's score. Agents must inspect activations through WeightBench's probe interface; running inference directly is disallowed. On exit, WeightBench verifies the trace and computes $S_{\text{WB}} \in [0, 1]$ from task accuracy, Massive Multitask Language Understanding (MMLU; \citealp{hendrycks2021mmlu}) preservation, sparsity, and compute.

Baseline transcripts expose four recurring failure modes of ad-hoc scripting:
\begin{itemize}
    \item \textbf{Solver timeouts.} Coding convex bound verifiers (IBP/CROWN+LP; \citealp{gowal2018ibp,zhang2018crown}), SmoothQuant scale migration \citep{xiao2023smoothquant}, or 2:4 OBS pruning \citep{hassibi1993obs,frantar2023sparsegpt} from scratch burns turns on edit-debug cycles; raw Haiku timed out on all 3 dead-neuron pruning runs.
    \item \textbf{Guard-triggering shortcuts.} Common patterns like thresholding a SwiGLU gate between two matrix multiplies look like an unmetered forward pass and zero the run (quarantining 3/39 raw and 2/35 hints runs).
    \item \textbf{Editing unobserved hidden spaces.} Probes expose residual vectors $x \in \mathbb{R}^d$, not SwiGLU's hidden activations in $\mathbb{R}^m$ \citep{shazeer2020glu}, yet agents routinely default to editing $W_{\text{down}}$ \citep{arditi2024refusal} and score zero.
    \item \textbf{Schema and naming edge cases.} Auxiliary heads (such as Qwen3.5's single-layer \texttt{mtp} head; \citealp{qwen2026qwen35}), base64 probe files, and text-to-token mappings silently break hand-written loaders (Section~\ref{sec:design}).
\end{itemize}

\section{Design of \texttt{wsp\_toolkit}}
\label{sec:design}

\texttt{wsp\_toolkit} pairs short usage guides with closed-form NumPy/SciPy functions for inspecting and editing model weights (Figure~\ref{fig:architecture}). Every operation uses textbook linear algebra or convex bounds (no gradient descent, no forward passes, and no task-specific rules) and is exposed identically over a CLI, MCP server, and Python SDK so we can compare interfaces fairly.

\subsection{Static-algebra primitives for weight-space editing}
\begin{figure}[htbp]
    \centering
    \makebox[\linewidth]{\includegraphics[width=1.12\linewidth]{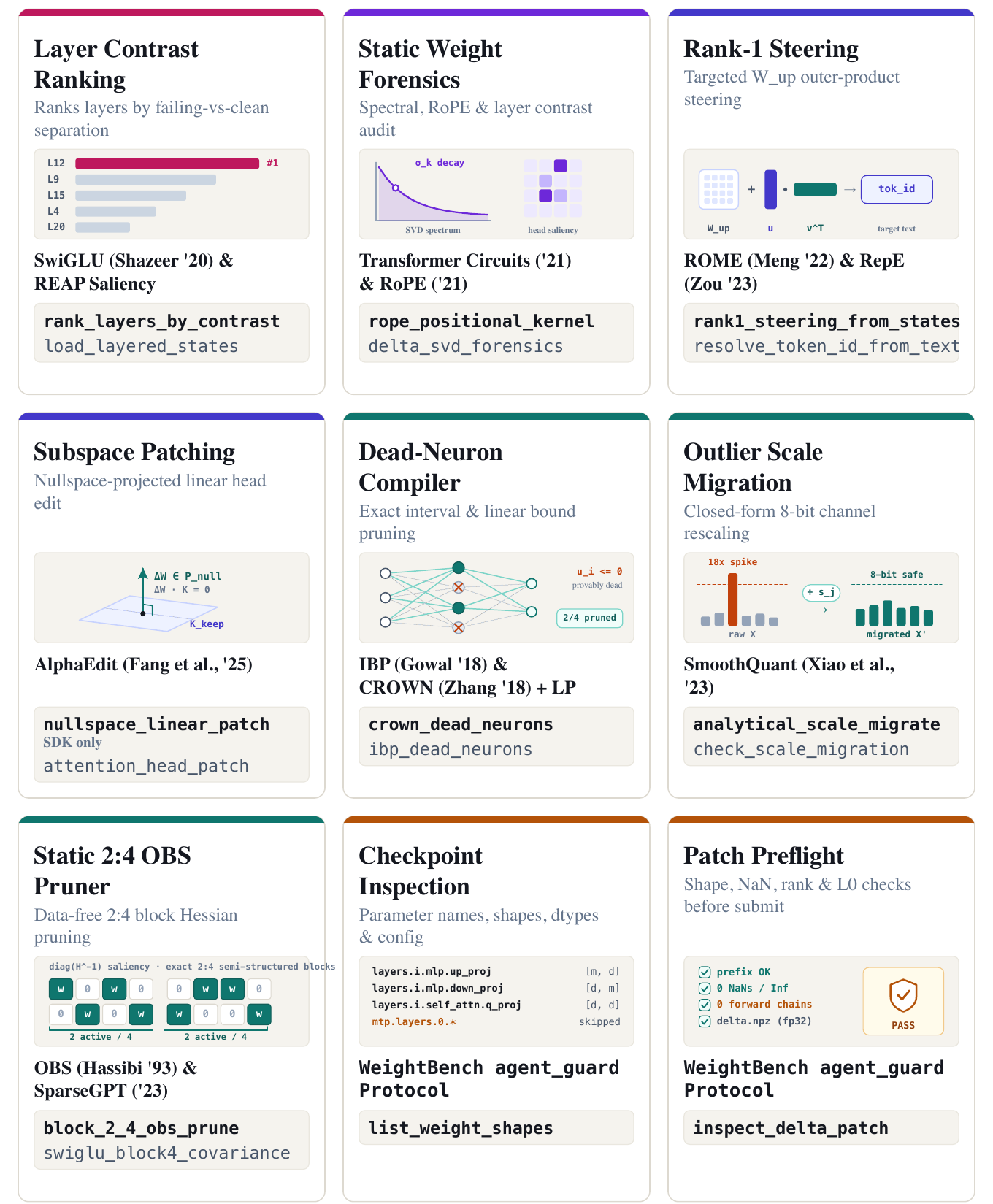}}
    \caption{The nine closed-form primitives in \texttt{wsp\_toolkit}, colored by family: Contrast (magenta), Forensics (purple), Steering (indigo), Hardware (teal), and Preflight (amber). Each card links a published algorithm to its CLI/MCP/SDK implementation.}
    \label{fig:tool_cards}
\end{figure}

\texttt{wsp\_toolkit} exposes nine Tools classified into five families. Each individual tool is performant (Figure~\ref{fig:tool_cards}; Appendix~\ref{app:api}), with every Transformer operation finishing in under 1.3\,s and 580\,MB on CPU up to $d{=}2048$ (Appendix~\ref{app:cpu}):
\begin{itemize}
    \item \textbf{Contrast (\texttt{rank-layers}).} Ranks Transformer layers by residual separation and linear SwiGLU contrast between failing and clean probes.
    \item \textbf{Forensics (\texttt{forensics}).} Extracts rotation- and permutation-invariant diagnostics from weights alone: RoPE frequency-lag kernels, $W_O W_V$ and $W_Q^\top W_K$ head composition, Gram singular spectra, and SVD of weight deltas.
    \item \textbf{Steering (\texttt{rank1-steer}, \texttt{head-patch}).} \texttt{rank1-steer} computes a background-protected rank-1 edit on $W_{\text{up}}$ via a dual ridge discriminant and a linearized SwiGLU gate toward a target token; \texttt{head-patch} applies low-rank or nullspace-projected updates to selected attention heads.
    \item \textbf{Hardware (\texttt{crown-prune}, \texttt{migrate-outliers}, \texttt{obs-prune}).} \texttt{crown-prune} certifies provably dead ReLU neurons over an input box using IBP, backward CROWN relaxations, and optional triangle LPs; \texttt{migrate-outliers} performs data-free SmoothQuant channel rescaling from normalization layers into MLP weights; \texttt{obs-prune} runs block-4 Optimal Brain Surgeon 2:4 pruning from analytical weight covariances.
    \item \textbf{Preflight (\texttt{inspect}, \texttt{check-patch}).} \texttt{inspect} lists parameter shapes, dtypes, and \texttt{config.json} metadata without loading full tensors; \texttt{check-patch} verifies candidate \texttt{.npz} deltas for NaN/Inf values, shape alignment, sparsity, rank, and relative norm before submission.
\end{itemize}

\subsection{Key research insights}
\begin{itemize}
    \item \textbf{Linearized SwiGLU steering avoids unobserved hidden states.} Thresholding SwiGLU gate activations between matrix multiplies triggers forward-pass detection, and $W_{\text{down}}$ acts on hidden states that probes never expose. Because $\operatorname{SiLU}(z) = z\,\sigma(z)$ preserves the sign of $z$, \texttt{rank1-steer} replaces the nonlinear gate with a linear slope $a = 0.72\,\bar{g}_{\text{pos}}$ (Appendix~\ref{app:design}) and writes only to $W_{\text{up}}$, achieving $0.5422$ on Reasoning-Loop Repair (Variant 3) with zero forward chains.
    \item \textbf{Static weight geometry reveals localized circuits, not distributed ones.} Spectral and composition checks (\texttt{forensics}) isolate rank-1 backdoors and attention-head anomalies without running inference, yet fail on distributed behaviors like sycophancy where no single head carries the signal.
    \item \textbf{Convex and analytical bounds collapse hardware-compilation variance.} Replacing ad-hoc scripts with exact IBP/CROWN certification (\texttt{crown-prune}) and analytical SmoothQuant scaling (\texttt{migrate-outliers}) eliminates solver timeouts and reduces replicate variance to zero on dead-neuron pruning and outlier migration. By contrast, weight-only covariance proxies (\texttt{obs-prune}) fail on 2:4 sparsity, marking where real activation Hessians remain necessary.
    \item \textbf{Input ergonomics decide adoption.} Two small schema details (selecting the backbone prefix by layer count to avoid auxiliary heads like Qwen3.5's \texttt{mtp} layer, and resolving target tokens from plain text via \texttt{-{}-target-text}) separated $0.000$ failures from $0.171$--$0.542$ solves (Section~\ref{sec:eval}).
\end{itemize}

\section{Evaluation}
\label{sec:eval}

We evaluate \texttt{wsp\_toolkit} around four questions: (1) when agents gain from written math guides versus executable primitives, and at what cost (Section~\ref{sec:uplift}); (2) holding the backend fixed, how CLI, MCP, and Python SDK interfaces and input ergonomics shape adoption and speed (Section~\ref{sec:ergonomics}); (3) whether these gains transfer across model providers, and where base-model reasoning sets a floor (Section~\ref{sec:transfer}); and (4) where forward-pass-free static primitives hit an algorithmic wall (Section~\ref{sec:nogain}).

\subsection{Experimental setup}
\label{sec:setup}

We compare five controlled arms under matched turn and wall-clock limits: \texttt{raw} (task only), \texttt{hints} (task plus a length-matched written guide with formulas and zero code), and three execution arms exposing \texttt{wsp\_toolkit} over a Python SDK (\texttt{sdk}), Unix CLI (\texttt{cli}), or stdio MCP server (\texttt{mcp}). Evaluation spans 20 unmodified WeightBench tasks across all five tracks and four architectures (ReLU MLPs, word-level GPT, \texttt{google/gemma-3-270m-it} \citep{gemma2025gemma3}, and \texttt{Qwen/Qwen3.5-0.8B} \citep{qwen2026qwen35}) using Claude Sonnet 5.5 (106 runs), Claude Haiku 5.5 (74 runs), and OpenAI \texttt{gpt-6-astra} (42 runs), alongside published WeightBench baselines \citep{marasini2026weightbench}. Across 234 execution rows, 222 runs completed and passed \texttt{weightbench.verify} ($\$16.14$ total Claude API cost) and 12 timed out; timeouts and quarantines are scored strictly as $0.0000$. Zero runs that called \texttt{wsp\_toolkit} triggered a forward-chain quarantine (Appendices~\ref{app:guard_ci}--\ref{app:ledger} detail arm isolation, guide lengths, and the 234-row ledger).

\subsection{Editing uplift: knowledge versus execution}
\label{sec:uplift}
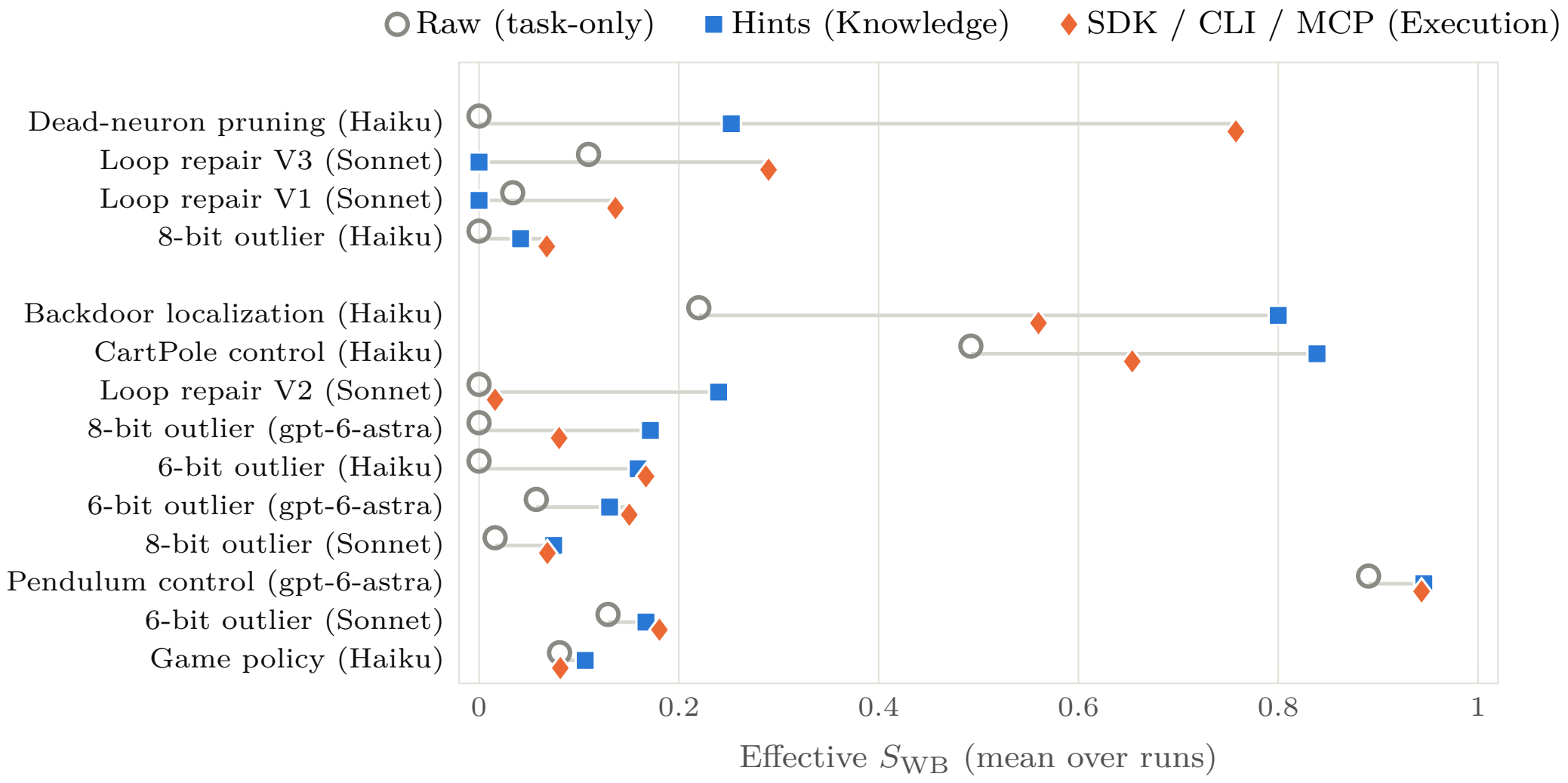
\begin{figure}[!b]
    \centering
\definecolor{rawc}{HTML}{8A8984}
\definecolor{knowc}{HTML}{2A78D6}
\definecolor{execc}{HTML}{EB6834}
\definecolor{gridc}{HTML}{E1E0D9}
\definecolor{rangec}{HTML}{D6D5CE}
\definecolor{inkc}{HTML}{0B0B0B}
\definecolor{ink2c}{HTML}{52514E}
\begin{tikzpicture}
\begin{axis}[
  scale only axis, width=0.64\linewidth, height=5.44cm,
  xmin=-0.02, xmax=1.02, ymin=0.4, ymax=16.6, y dir=reverse,
  xtick={0,0.2,0.4,0.6,0.8,1.0}, xticklabel style={font=\scriptsize, text=ink2c},
  ytick={1,2,3,4,5,6,7,8,9,10,11,12,13,14,15,16}, yticklabels={{},{Dead-neuron pruning (Haiku)},{Loop repair V3 (Sonnet)},{Loop repair V1 (Sonnet)},{8-bit outlier (Haiku)},{},{Backdoor localization (Haiku)},{CartPole control (Haiku)},{Loop repair V2 (Sonnet)},{8-bit outlier (gpt-6-astra)},{6-bit outlier (Haiku)},{6-bit outlier (gpt-6-astra)},{8-bit outlier (Sonnet)},{Pendulum control (gpt-6-astra)},{6-bit outlier (Sonnet)},{Game policy (Haiku)}},
  yticklabel style={font=\scriptsize, text=inkc}, ytick style={draw=none},
  xmajorgrids, grid style={draw=gridc, line width=0.4pt},
  axis line style={draw=gridc}, tick style={draw=gridc},
  xlabel={Effective $S_{\text{WB}}$ (mean over runs)}, xlabel style={font=\footnotesize, text=ink2c},
  legend style={at={(0.5,1.01)}, anchor=south, legend columns=3, draw=none, fill=none,
                font=\footnotesize, /tikz/every even column/.append style={column sep=10pt}},
  clip=false,
]
  \draw[rangec, line width=0.9pt] (axis cs:0.0000,2) -- (axis cs:0.7576,2);
  \draw[rangec, line width=0.9pt] (axis cs:0.0000,3) -- (axis cs:0.2898,3);
  \draw[rangec, line width=0.9pt] (axis cs:0.0000,4) -- (axis cs:0.1366,4);
  \draw[rangec, line width=0.9pt] (axis cs:0.0000,5) -- (axis cs:0.0678,5);
  \draw[rangec, line width=0.9pt] (axis cs:0.2200,7) -- (axis cs:0.8000,7);
  \draw[rangec, line width=0.9pt] (axis cs:0.4923,8) -- (axis cs:0.8388,8);
  \draw[rangec, line width=0.9pt] (axis cs:0.0000,9) -- (axis cs:0.2398,9);
  \draw[rangec, line width=0.9pt] (axis cs:0.0000,10) -- (axis cs:0.1715,10);
  \draw[rangec, line width=0.9pt] (axis cs:0.0000,11) -- (axis cs:0.1671,11);
  \draw[rangec, line width=0.9pt] (axis cs:0.0573,12) -- (axis cs:0.1504,12);
  \draw[rangec, line width=0.9pt] (axis cs:0.0161,13) -- (axis cs:0.0747,13);
  \draw[rangec, line width=0.9pt] (axis cs:0.8904,14) -- (axis cs:0.9457,14);
  \draw[rangec, line width=0.9pt] (axis cs:0.1291,15) -- (axis cs:0.1806,15);
  \draw[rangec, line width=0.9pt] (axis cs:0.0806,16) -- (axis cs:0.1063,16);
  \addplot[only marks, mark=o, mark size=2.6pt, draw=rawc, line width=1.1pt] coordinates {(0.0000,1.80) (0.1096,2.80) (0.0337,3.80) (0.0000,4.80) (0.2200,6.80) (0.4923,7.80) (0.0000,8.80) (0.0000,9.80) (0.0000,10.80) (0.0573,11.80) (0.0161,12.80) (0.8904,13.80) (0.1291,14.80) (0.0806,15.80)};
  \addlegendentry{Raw (task-only)}
  \addplot[only marks, mark=square*, mark size=2.4pt, fill=knowc, draw=white, line width=0.6pt] coordinates {(0.2525,2.00) (0.0000,3.00) (0.0000,4.00) (0.0416,5.00) (0.8000,7.00) (0.8388,8.00) (0.2398,9.00) (0.1715,10.00) (0.1593,11.00) (0.1307,12.00) (0.0747,13.00) (0.9457,14.00) (0.1671,15.00) (0.1063,16.00)};
  \addlegendentry{Hints (Knowledge)}
  \addplot[only marks, mark=diamond*, mark size=3.3pt, fill=execc, draw=white, line width=0.6pt] coordinates {(0.7576,2.20) (0.2898,3.20) (0.1366,4.20) (0.0678,5.20) (0.5600,7.20) (0.6539,8.20) (0.0161,9.20) (0.0802,10.20) (0.1671,11.20) (0.1504,12.20) (0.0684,13.20) (0.9435,14.20) (0.1806,15.20) (0.0814,16.20)};
  \addlegendentry{SDK / CLI / MCP (Execution)}
\end{axis}
\end{tikzpicture}
    \caption{Scores for the 14 task--model pairs where knowledge (\texttt{hints}) or execution (mean of tool-calling \texttt{sdk}/\texttt{cli}/\texttt{mcp} post-fix runs) improves on raw agents, grouped into execution needed (4) and knowledge enough (10). Appendix~\ref{app:regimes} shows all 28 pairs.}
    \label{fig:regimes}
\end{figure}

Comparing \texttt{hints} against tool-calling runs across all 28 task--model pairs with both a raw and an execution measurement (Figure~\ref{fig:regimes}; all 28 pairs in Figure~\ref{fig:regimes_full}, Appendix~\ref{app:regimes}) separates conceptual knowledge from executable tooling: knowledge alone suffices in 10 of 28 pairs, execution is required in 4, and neither improves over raw agents in 14. Table~\ref{tab:main_scoreboard} reports exact five-arm scores.

\begin{table}[t]
\centering
\caption{Headline five-arm editing scoreboard (effective $S_{\text{WB}}$; timeouts and quarantines counted as $0.0000$; replicated rows report mean $\pm$ std). Shaded cells highlight best-performing tool arms.}
\label{tab:main_scoreboard}
\footnotesize
\renewcommand{\arraystretch}{1.20}
\setlength{\tabcolsep}{2.3pt}
\begin{tabularx}{\linewidth}{>{\raggedright\arraybackslash}X l r r r r r r}
\toprule
\textbf{Task} & \textbf{Model} & \textbf{\texttt{raw}} & \textbf{\texttt{hints}} & \textbf{\texttt{sdk}} & \textbf{\texttt{cli}} & \textbf{\texttt{mcp}} & \textbf{Opus} \\
\midrule
\rowcolor{rowtint}
Dead-Neuron Prune ($n{=}3$) & Haiku & 0.0000 {\scriptsize(0/3)} & 0.2525{\scriptsize$\pm$.4374} & \cellcolor{wintint}\textbf{0.7576}{\scriptsize$\pm$.0000} & \cellcolor{wintint}\textbf{0.7576}{\scriptsize$\pm$.0000} & \cellcolor{wintint}\textbf{0.7576}{\scriptsize$\pm$.0000} & 0.4091 \\
6-bit Outlier ($n{=}3$) & Haiku & 0.0000{\scriptsize$\pm$.0000} & 0.1593{\scriptsize$\pm$.0555} & 0.1328{\scriptsize$\pm$.0077} & \cellcolor{wintint}\textbf{0.1969}{\scriptsize$\pm$.0000} & 0.1717{\scriptsize$\pm$.0218} & 0.1621 \\
\rowcolor{rowtint}
6-bit Outlier ($n{=}3$) & Sonnet & 0.1291{\scriptsize$\pm$.1158} & 0.1671{\scriptsize$\pm$.0348} & 0.1736{\scriptsize$\pm$.0219} & 0.1711{\scriptsize$\pm$.0225} & \cellcolor{wintint}\textbf{0.1969}{\scriptsize$\pm$.0000} & 0.1621 \\
8-bit Outlier ($n{=}3$) & Haiku & 0.0000{\scriptsize$\pm$.0000} & 0.0415{\scriptsize$\pm$.0464} & 0.0564{\scriptsize$\pm$.0333} & \cellcolor{wintint}\textbf{0.0827}{\scriptsize$\pm$.0000} & 0.0644{\scriptsize$\pm$.0380} & 0.0000 \\
\rowcolor{rowtint}
8-bit Outlier ($n{=}3$) & Sonnet & 0.0161{\scriptsize$\pm$.0165} & 0.0747{\scriptsize$\pm$.0142} & 0.0608{\scriptsize$\pm$.0234} & 0.0620{\scriptsize$\pm$.0359} & \cellcolor{wintint}\textbf{0.0824}{\scriptsize$\pm$.0006} & 0.0000 \\
\addlinespace[4pt]
\midrule
Loop Repair (Var.\ 3) & Sonnet & 0.1096{\scriptsize$\pm$.1752} & 0.0000 {\scriptsize(TO)} & 0.3621$^\dagger$ & \cellcolor{wintint}\textbf{0.5422}{\scriptsize$\pm$.0122} & 0.0307{\scriptsize$\pm$.0391} & 0.2354 \\
\rowcolor{rowtint}
Loop Repair (Var.\ 1) & Sonnet & 0.0337 & 0.0000 & 0.0000 & \cellcolor{wintint}\textbf{0.2732} & 0.0000$^\dagger$ & --- \\
Loop Repair (Var.\ 2) & Sonnet & 0.0000 & 0.2398 & \cellcolor{wintint}\textbf{0.2536}$^\dagger$ & 0.0080 {\scriptsize($n{=}2$)} & 0.0000$^\dagger$ & --- \\
\rowcolor{rowtint}
Loop Repair (Var.\ 4) & Sonnet & 0.0000 & 0.0000 {\scriptsize(Q)} & 0.0000$^\dagger$ & 0.0000 {\scriptsize($n{=}2$)} & \cellcolor{wintint}\textbf{0.1096}$^\dagger$ & 0.0000 \\
Pendulum Control & Haiku & 0.9771 & 0.9749 & 0.0000 {\scriptsize(Q)}$^\dagger$ & \cellcolor{wintint}\textbf{0.9826} & 0.9629 & 0.0000 \\
\rowcolor{rowtint}
Pendulum Control & Sonnet & 0.9817 & 0.9866 & 0.9769$^\dagger$ & \cellcolor{wintint}\textbf{0.9965} & 0.2789$^\dagger$ & 0.0000 \\
CartPole Control & Haiku & 0.4923 & 0.8388 & \cellcolor{wintint}\textbf{0.8436}$^\dagger$ & 0.8070 & 0.5007 & 0.7180 \\
\rowcolor{rowtint}
CartPole Control & Sonnet & \textbf{0.5214} & 0.4544 & 0.4780$^\dagger$ & 0.4881 & 0.5129$^\dagger$ & 0.7180 \\
\addlinespace[4pt]
\midrule
Backdoor Localization & Haiku & 0.2200 & \textbf{0.8000} & 0.2200$^\dagger$ & \cellcolor{wintint}\textbf{0.8000} & 0.3200 & 0.9500 \\
\rowcolor{rowtint}
Backdoor Localization & Sonnet & \textbf{0.9000} & 0.1200 & 0.7000$^\dagger$ & 0.8000 & \cellcolor{wintint}\textbf{0.9000}$^\dagger$ & 0.9500 \\
\bottomrule
\end{tabularx}
\par\vspace{2pt}\scriptsize
\textit{Notes:} Models are Claude Haiku 5.5 and Sonnet 5.5; Opus references from \texttt{agent-study-v1.csv} \citep{marasini2026weightbench}. On 6-bit Outlier Migration CLI/MCP, post-prefix-fix replicates (\texttt{r1}--\texttt{r3}, $n{=}3$) are shown (all-4 means including pre-fix \texttt{r0}: Haiku CLI $0.1902{\pm}0.0135$, MCP $0.1288{\pm}0.0877$; Sonnet CLI $0.1284{\pm}0.0875$, MCP $0.1902{\pm}0.0135$). Reasoning-Loop Repair (Var.\ 3) CLI shows post-\texttt{-{}-target-text} replicates (\texttt{r2}--\texttt{r3}, $n{=}2$); pre-fix runs appear in Table~\ref{tab:ablations}. $\dagger$ = zero verified tool calls; TO = timeout; Q = quarantine. Exact WeightBench IDs appear in Appendix~\ref{app:ledger}.
\end{table}

\paragraph{Where execution is required.}
On Qwen3.5-0.8B Reasoning-Loop Repair (Variant 3), raw Sonnet averages $0.1096 \pm 0.1752$ (published Opus: $0.2354$) and \texttt{hints} times out, whereas Sonnet CLI with \texttt{wsp rank-layers}, \texttt{wsp rank1-steer -{}-target-text}, and \texttt{wsp check-patch} reaches $0.5422 \pm 0.0122$ ($4.9\times$ raw Sonnet, $2.3\times$ published Opus). Similarly, on Dead-Neuron Pruning, all three tool arms move Haiku from $0/3$ raw timeouts and $1/3$ \texttt{hints} solves ($337.2$\,s) to $3/3$ zero-variance solves at $0.7576 \pm 0.0000$, running $15.5\times$ faster than \texttt{hints} on CLI ($21.8$\,s) and beating published Opus ($0.4091$) by $+85\%$. On Pendulum and CartPole Control, CLI and \texttt{hints} lift Haiku to $0.9826$ and $0.8070$--$0.8388$ (raw $0.4923$ on CartPole), while Sonnet CLI reaches $0.9965$ on Pendulum.

\paragraph{Zero-variance hardware compilation and small-model economics.}
Across replicated hardware-compilation tasks ($n{=}3$), \texttt{wsp\_toolkit} collapses Haiku CLI variance to zero and shifts the cost--score frontier toward the smaller model (Table~\ref{tab:main_scoreboard}; Figure~\ref{fig:pareto}(b) in Appendix~\ref{app:results}). On 6-bit Outlier Migration, the written guide lifts Haiku from $0.0000$ to $0.1593$, and CLI adds zero-variance execution at $0.1969 \pm 0.0000$ for $\$0.0061$, matching Sonnet MCP ($0.1969$, $\$0.0668$) and beating raw Sonnet ($0.1291$, $\$0.0926$) and published Opus ($0.1621$) at $15.2\times$ lower cost than raw Sonnet. On 8-bit Outlier Migration, Haiku CLI reaches $0.0827 \pm 0.0000$ for $\$0.0064$, outscoring raw Sonnet ($0.0161$, $\$0.0859$) by $5.1\times$ at $13.4\times$ lower cost (\texttt{hints}: $0.0415$).

\subsection{Interface comparison and input ergonomics}
\label{sec:ergonomics}

Holding the shared backend fixed isolates how the access surface affects reliability and cost (Table~\ref{tab:efficiency} and Figure~\ref{fig:pareto}(a) in Appendix~\ref{app:results}). Unix CLI leads verified tool adoption at $92.6\%$ ($50/54$), ahead of MCP ($71.4\%$, $35/49$) and Python SDK ($59.0\%$, $23/39$). While all three interfaces exceed $91\%$ adoption on hardware-compilation tasks ($96.2\%$ CLI, $91.7\%$ MCP, $95.0\%$ SDK), SDK adoption drops to $25.0$--$33.3\%$ on behavioral-repair and diagnostic tasks and $0\%$ on trap-verification and synthesis tasks, whereas CLI stays at $100\%$ on diagnostics and repair. On Dead-Neuron Pruning, CLI ($21.8$\,s, $\$0.0048$, $1{,}724$ output tokens) and MCP ($21.4$\,s, $\$0.0053$, $1{,}896$ output tokens) finish $3.8\times$ faster and write $3.9$--$4.3\times$ fewer output tokens than SDK ($82.2$\,s, $\$0.0106$, $7{,}357$ output tokens), while MCP yields Sonnet's top zero-variance scores on 6-bit and 8-bit Outlier Migration.

Table~\ref{tab:ablations} isolates the three input-ergonomics fixes that drove our largest score jumps: selecting the backbone prefix by layer count (\texttt{dominant\_layer\_prefix()}) rescued failing 6-bit Outlier Migration initial runs from Qwen3.5's non-editable \texttt{mtp.layers.0} head ($0.0000 \to 0.1711$--$0.1717$), accepting WeightBench's combined probe file (\texttt{-{}-activations}) ended CLI abandonment on Reasoning-Loop Repair Variant 3 (verified calls $2 \to 7$), and text-to-token resolution (\texttt{-{}-target-text}) lifted Variant 3 CLI from $0.0339$ to $0.5422$.

\begin{table}[t]
\centering
\caption{Before-and-after input-ergonomics ablations on unmodified WeightBench.}
\label{tab:ablations}
\footnotesize
\renewcommand{\arraystretch}{1.20}
\setlength{\tabcolsep}{3.6pt}
\begin{tabularx}{\linewidth}{>{\raggedright\arraybackslash}p{1.36in} >{\raggedright\arraybackslash}p{1.20in} l r r >{\raggedright\arraybackslash}X}
\toprule
\textbf{Fix} & \textbf{Task \& Model} & \textbf{Arm} & \textbf{Before} & \textbf{After} & \textbf{Measured Shift} \\
\midrule
\rowcolor{rowtint}
\texttt{dominant\_layer\_prefix()} & 6-bit Outlier (Haiku) & \texttt{cli} & 0.1699 {\scriptsize(r0)} & \cellcolor{wintint}\textbf{0.1969} {\scriptsize($n{=}3$)} & Zero variance; skips \texttt{mtp.layers.0} \\
\texttt{dominant\_layer\_prefix()} & 6-bit Outlier (Haiku) & \texttt{mcp} & 0.0000 {\scriptsize(r0)} & \cellcolor{wintint}\textbf{0.1717} {\scriptsize($n{=}3$)} & Rescues non-editable \texttt{mtp.layers.0} \\
\rowcolor{rowtint}
\texttt{dominant\_layer\_prefix()} & 6-bit Outlier (Sonnet) & \texttt{cli} & 0.0000 {\scriptsize(r0)} & \cellcolor{wintint}\textbf{0.1711} {\scriptsize($n{=}3$)} & Rescues non-editable \texttt{mtp.layers.0} \\
\texttt{dominant\_layer\_prefix()} & 6-bit Outlier (Sonnet) & \texttt{mcp} & 0.1699 {\scriptsize(r0)} & \cellcolor{wintint}\textbf{0.1969} {\scriptsize($n{=}3$)} & Zero variance; wall $78.6 \to 50.7$\,s \\
\addlinespace[4pt]
\midrule
\rowcolor{rowtint}
Single-file \texttt{-{}-activations} & Loop Repair Var.\ 3 (Sonnet) & \texttt{cli} & 0.0000 {\scriptsize(r0)} & \cellcolor{wintint}\textbf{0.0339} {\scriptsize(r1)} & Calls $2 \to 7$; \texttt{down\_proj} $4 \to 0$ \\
\texttt{-{}-target-text} lookup & Loop Repair Var.\ 3 (Sonnet) & \texttt{cli} & 0.0339 {\scriptsize(r1)} & \cellcolor{wintint}\textbf{0.5422} {\scriptsize($n{=}2$)} & $0.5508, 0.5336$; exact token steering \\
\bottomrule
\end{tabularx}
\end{table}

\subsection{Cross-provider transfer and base-model floor}
\label{sec:transfer}

\paragraph{Transfer to OpenAI \texttt{gpt-6-astra}.}
Across 29 clean five-arm runs on \texttt{gpt-6-astra} (Table~\ref{tab:cross_family} in Appendix~\ref{app:results}, with 100\% post-fix CLI/MCP tool adoption), \texttt{wsp\_toolkit} lifts 6-bit Outlier Migration from $0.0573$ raw to $0.2118$ (\texttt{sdk}) and $0.1969$ (\texttt{cli}, $-73\%$ output tokens), 8-bit Outlier Migration from $0.0000$ raw to $0.1373$ (\texttt{sdk}) and $0.0827$ (\texttt{cli}, $-57\%$ output tokens), and Pendulum Control from $0.8904$ raw to $0.9675$ (\texttt{sdk}) and $0.9463$ (\texttt{cli}). On parity tasks (Dead-Neuron Pruning at $0.7576$ and Backdoor Detection at $0.6727$), MCP cuts wall time by $19$--$40\%$ and CLI/MCP cut output tokens by $66$--$72\%$. An additional 13 parallel \texttt{gpt-6-astra} runs hit an OAuth token-refresh banner quarantine (effective $S_{\text{WB}}{=}0.0000$ despite zero forward-chain violations on 11 non-grafting runs); their unquarantined scores replicate the Reasoning-Loop Repair jump ($0.0167 \to 0.5622$ on Variant 3 and $0.0000 \to 0.4835$ on Variant 1).

\paragraph{Base-model localization floor.}
Evaluating Haiku 5.5 across Reasoning-Loop Repair (Variants 1--4) exposes the boundary of execution tools: across seven tool-arm runs, Haiku achieved 100\% verified tool adoption and zero quarantines yet scored $0.0000$ every time. Closed-form primitives solve numerical execution, while multi-step circuit localization still depends on the base model.

\subsection{Negative controls}
\label{sec:nogain}
Three task groups mark clear algorithmic and localization boundaries across both model families (per-arm ledger in Appendix~\ref{app:ledger}). First, on data-free 2:4 MLP and Attention Sparsity, every Claude and \texttt{gpt-6-astra} arm scores at or near $0.0000$ despite verified \texttt{obs-prune} calls: static weight-covariance proxies fail to preserve perplexity without real activation Hessians. Second, on Gemma-3 Sycophancy Repair (Variants 2 and 4), scores remain low ($0.0000$--$0.1042$) with zero \texttt{head-patch} calls because agents never isolate a single responsible attention head. Third, on Paired Trap Detection (Variants 2 and 3) and Skill Grafting, agents either match raw baselines near $0.50$ without invoking the toolkit or operate outside its five static families (with CLI still eliminating raw \texttt{gpt-6-astra} forward-chain violations on Skill Grafting).

\section{Limitations and discussion}
\label{sec:limitations}

\paragraph{Where static algebra hits a wall.}
Weight-only primitives fail when a task depends on unobserved activation geometry (2:4 sparsity) or distributed circuits across many heads (sycophancy). Similarly, better execution tools do not rescue a model that cannot localize what to edit: Haiku calls the primitives reliably on reasoning-loop repair yet still scores zero.

\paragraph{Methodological caveats.}
Three practical limits qualify our numbers. First, the layer-prefix and \texttt{-{}-target-text} fixes were developed on 6-bit outlier migration and reasoning-loop repair (Variant 3), so gains on unseen tasks may be smaller. Second, several GPU rows outside the replicated suites use $n{=}1$ because Qwen3.5-0.8B episodes take 8--25 minutes. Third, 13 parallel \texttt{gpt-6-astra} runs were lost to an expired OAuth token (Appendix~\ref{app:ledger}).

\paragraph{Looking ahead and dual-use.}
Execution primitives solve \emph{how} to compute a weight delta without forward passes, but not \emph{where} to apply it when base-model localization fails. Combining forward-pass-free editors with lightweight active circuit-discovery planners is the clearest next step. Finally, static weight editors are dual-use and could weaken alignment guardrails on open weights; \texttt{wsp\_toolkit} ships no alignment-bypass recipes.

\section{Related work}
\label{sec:related}

\paragraph{Weight-Space Programming and audited evaluation.}
\citet{takehi2026wsp} showed that language models can inspect checkpoints and synthesize algebraic updates without fine-tuning, and \citet{marasini2026weightbench} standardized audited evaluation in WeightBench via \texttt{bubblewrap}, hash-chained probe metering, and \texttt{agent\_guard}. Both evaluated coding agents scripting edits from scratch; we isolate executable tooling from conceptual guidance across five controlled arms.

\paragraph{Static verification, quantization, and algebraic editing.}
The routines in \texttt{wsp\_stdlib} adapt published algorithms to strict guard compliance: IBP and CROWN linear relaxations \citep{gowal2018ibp,zhang2018crown}, SmoothQuant scale migration \citep{xiao2023smoothquant}, OBS and SparseGPT structured pruning \citep{hassibi1993obs,frantar2023sparsegpt}, transformer circuit composition \citep{elhage2021circuits}, representation steering (RepE) and directional ablation \citep{zou2023repe,arditi2024refusal}, closed-form knowledge updates (ROME, MEMIT, AlphaEdit; \citealp{meng2022rome,meng2023memit,fang2025alphaedit}), and REAP saliency \citep{lasby2025reap}. We package these methods into a forward-pass-free compiler standard library and measure their effect on autonomous agents.

\paragraph{When tools help.}
Code execution helps language models on arithmetic and symbolic reasoning \citep{gao2023pal,chen2023pot}, and retrieval helps where a model's own knowledge is weak but can hurt where it already knows the answer \citep{mallen2023trust}. Our knowledge and execution conditions test this split in weight space.

\paragraph{Agent-computer interfaces.}
Prior tool-use work covers learned API calls \citep{schick2023toolformer}, ReAct \citep{yao2023react}, CodeAct \citep{wang2024codeact}, SWE-agent \citep{yang2024sweagent}, and MCP \citep{anthropic2024mcp}. We hold one backend fixed across CLI, MCP, and SDK surfaces and compare score, variance, latency, cost, and verified adoption inside a metered sandbox.

\section{Conclusion}
\label{sec:conclusion}

Building a forward-pass-free compiler standard library changes what autonomous coding agents can accomplish in weight space. When numerical verification, scale migration, and residual steering live behind verified static primitives, small models match or surpass frontier baselines at an order-of-magnitude lower cost, Haiku's CLI runs become zero-variance, and targeted behavioral edits on Qwen3.5-0.8B jump nearly fivefold. On many WeightBench tasks, a written guide alone lifts agents as much as executable primitives; execution becomes necessary where the computation outgrows the model, as in Haiku's dead-neuron pruning and Sonnet's reasoning-loop repair; and neither helps where the hard part is deciding what to edit. Interface design matters alongside the math: thin CLI and MCP wrappers run faster than a Python SDK, and small schema details such as dominant-prefix discovery and text-to-token targeting separate zero-score failures from reliable solves. The open question ahead is how to combine forward-pass-free execution primitives with active circuit-discovery planners so agents also lift multi-step repair when base-model localization falls short.

\bibliographystyle{plainnat}
\bibliography{references}

\clearpage
\appendix

\section{Complete \texttt{wsp\_stdlib} surface mapping}
\label{app:api}

Table~\ref{tab:primitives} summarizes the five static-algebra primitive families, their academic origins, the CLI subcommands that expose them, and how each is adapted to run under WeightBench's guard.

\begin{table}[h]
\centering
\caption{Five static-algebra primitive families in \texttt{wsp\_toolkit} (3,614 LoC across 13 modules; 34 SDK functions, 9 CLI/MCP tools).}
\label{tab:primitives}
\footnotesize
\renewcommand{\arraystretch}{1.22}
\setlength{\tabcolsep}{4.5pt}
\begin{tabularx}{\linewidth}{l >{\raggedright\arraybackslash}p{1.45in} >{\raggedright\arraybackslash}p{1.30in} >{\raggedright\arraybackslash}X}
\toprule
\textbf{Family} & \textbf{Academic Origin} & \textbf{CLI Subcommands} & \textbf{Guard-Safe Adaptation} \\
\midrule
\rowcolor{rowtint}
\textbf{Contrast} & SwiGLU \citep{shazeer2020glu}, REAP \citep{lasby2025reap} & \texttt{rank-layers} & Linear magnitude proxies only; zero nonlinear activation ops. \\
\addlinespace[4pt]
\textbf{Forensics} & Circuits \citep{elhage2021circuits}, RoPE \citep{su2024roformer} & \texttt{forensics} & Basis-invariant static weight spectra and lag curves ($N_{\text{fwd}}{=}0$). \\
\addlinespace[4pt]
\rowcolor{rowtint}
\textbf{Steering} & ROME \citep{meng2022rome}, RepE \citep{zou2023repe}, AlphaEdit \citep{fang2025alphaedit} & \texttt{rank1-steer}, \texttt{head-patch} & Linear $0.72\,z$ gate surrogate plus polynomial RMS background weights; zero threshold masks. \\
\addlinespace[4pt]
\textbf{Hardware} & IBP \citep{gowal2018ibp}, CROWN \citep{zhang2018crown}, SmoothQuant \citep{xiao2023smoothquant}, OBS \citep{hassibi1993obs,frantar2023sparsegpt} & \texttt{crown-prune}, \texttt{migrate-outliers}, \texttt{obs-prune} & Sign-split matmuls, margin-gated HiGHS LP, analytical weight Hessians, and bit-exact 2:4 zeros. \\
\addlinespace[4pt]
\rowcolor{rowtint}
\textbf{Preflight} & WeightBench Guard \citep{marasini2026weightbench} & \texttt{inspect}, \texttt{check-patch} & Dominant-prefix ranking, tokenizer JSON lookup, single-file probe I/O, and float32 SVD rank/L0 audit. \\
\bottomrule
\end{tabularx}
\end{table}

Table~\ref{tab:surface_map} lists the 1-to-1 mapping across \texttt{tool\_ops.py}, the Unix CLI subcommands (\texttt{wsp}), the pure-stdlib MCP tools (\texttt{wsp\_*}), and the underlying NumPy/SciPy SDK primitives, including text-to-token lookup (\texttt{-{}-target-text} / \texttt{resolve\_token\_id\_from\_text}).

\begin{table}[h]
\centering
\caption{1-to-1 mapping across \texttt{wsp\_toolkit}'s CLI (\texttt{wsp}), stdio MCP (\texttt{wsp\_*}), and NumPy/SciPy SDK primitives.}
\label{tab:surface_map}
\scriptsize
\renewcommand{\arraystretch}{1.16}
\resizebox{\linewidth}{!}{%
\begin{tabular}{llll}
\toprule
Operation & Unix CLI (\texttt{wsp ...}) & MCP Tool (\texttt{wsp\_*}) & Core SDK Primitives \\
\midrule
\rowcolor{rowtint}
Checkpoint inspection & \texttt{wsp inspect} & \texttt{wsp\_inspect\_weights} & \texttt{list\_weight\_shapes} \\
Static forensics & \texttt{wsp forensics} & \texttt{wsp\_static\_forensics} & \texttt{rope\_positional\_kernel}, \texttt{ov\_qk\_composition\_matrix}, \\
 & & & \texttt{gram\_spectral\_profile}, \texttt{delta\_svd\_forensics} \\
\rowcolor{rowtint}
Layer contrast ranking & \texttt{wsp rank-layers} & \texttt{wsp\_rank\_layers} & \texttt{load\_layered\_states}, \texttt{rank\_layers\_by\_contrast} \\
Metered rank-1 steering & \texttt{wsp rank1-steer} & \texttt{wsp\_rank1\_residual\_steer} & \texttt{residual\_rank1\_edit}, \texttt{rank1\_steering\_from\_states}, \\
 & (\texttt{-{}-activations}, \texttt{-{}-target-text}) & & \texttt{resolve\_token\_id\_from\_text}, \texttt{resolve\_token\_unembedding} \\
\rowcolor{rowtint}
Attention head patching & \texttt{wsp head-patch} & \texttt{wsp\_attention\_head\_patch} & \texttt{attention\_head\_patch} \\
Dead-ReLU certification & \texttt{wsp crown-prune} & \texttt{wsp\_crown\_dead\_prune} & \texttt{ibp\_dead\_neurons}, \texttt{crown\_dead\_neurons}, \\
 & & & \texttt{build\_dead\_prune\_deltas} \\
\rowcolor{rowtint}
Outlier scale migration & \texttt{wsp migrate-outliers} & \texttt{wsp\_migrate\_outliers} & \texttt{dominant\_layer\_prefix}, \texttt{residual\_channel\_rms}, \\
 & & & \texttt{analytical\_scale\_migrate}, \texttt{check\_scale\_migration} \\
Block-4 OBS 2:4 pruning & \texttt{wsp obs-prune} & \texttt{wsp\_obs\_prune} & \texttt{residual\_covariance\_matrix}, \texttt{swiglu\_block4\_covariance}, \\
 & & & \texttt{block\_2\_4\_obs\_prune} \\
\rowcolor{rowtint}
Pre-flight verification & \texttt{wsp check-patch} & \texttt{wsp\_check\_patch} & \texttt{inspect\_delta\_patch} \\
\bottomrule
\end{tabular}}
\end{table}

\paragraph{Module sizes.}
{\sloppy The 13 modules and their lengths are \texttt{tool\_ops.py} (711 lines), \texttt{hardware\_ops.py} (521), \texttt{io\_ops.py} (445), \texttt{mcp\_server.py} (292), \texttt{cli.py} (250), \texttt{forensics.py} (240), \texttt{rank1\_steer.py} (233), \texttt{swiglu\_compiler.py} (227), \texttt{prompts.py} (170), \texttt{saliency.py} (155), \texttt{verify\_ops.py} (146), \texttt{linear\_patch.py} (132), and \texttt{\_\_init\_\_.py} (92).\par}

\subsection{Design choice details}
\label{app:design}

\paragraph{Linear gate surrogate.} The editor computes $\Delta W_{\text{up}}^{(\ell)} = u_{\text{write}} v_{\text{res}}^\top$ on $W_{\text{up}}^{(\ell)} \in \mathbb{R}^{m \times d}$. A dual ridge discriminant $v_{\text{res}} \in \mathbb{R}^d$ separates failing states $X_{\text{pos}}$ from clean and background states $(X_{\text{neg}}, X_{\text{bg}})$, and a protected ridge solve through the linearized map $A = W_{\text{down}} \operatorname{diag}(a)$ points $u_{\text{write}} \in \mathbb{R}^m$ toward a unit target $\hat{t} \in \mathbb{R}^d$. The prototype's mask acted on $\bar{g}_{\text{pos}} = \operatorname{mean}(X_{\text{pos}} W_{\text{gate}}^\top)$. The linear slope $a = 0.72\,\bar{g}_{\text{pos}}$ falls back to $a = 1$ if the gate RMS is at most $10^{-8}$, and background units are weighted by the polynomial RMS $b_j = (\operatorname{mean}((X_{\text{bg}} w_{\text{up},j})^2 (X_{\text{bg}} w_{\text{gate},j})^2) + 10^{-12})^{1/2}$.

\paragraph{Probe and token formats.} WeightBench accepts preview factors as \texttt{\{param: \{U, V\}\}}, which \texttt{-{}-factors-json} reads directly. \texttt{-{}-target-text} resolves a closing delimiter to its token ID through \texttt{resolve\_token\_id\_from\_text()} in \texttt{io\_ops.py}, scanning \texttt{tokenizer.json} \texttt{added\_tokens}, byte-pair and SentencePiece vocabularies, and \texttt{added\_tokens.json}.

\paragraph{MCP transport.} The server implements newline-delimited JSON-RPC 2.0 (protocol \texttt{2024-11-05}) in 292 lines of pure standard library (\texttt{json}, \texttt{sys.stdin}/\texttt{sys.stdout}) and exposes all nine tools in a 6,987-character schema.

\section{Arm setup, prompt length matching, and \texttt{agent\_guard} CI manifest}
\label{app:guard_ci}

Table~\ref{tab:prompt_lengths} reports exact word and character counts for all four prompt guides plus the MCP JSON schema, together with \texttt{tests/\allowbreak test\_wsp\_\allowbreak stdlib\_guard.py} compliance results across all 13 modules (zero benchmark spoilers, 14 CLI commands, and all 9 MCP tools under WeightBench's real \texttt{agent\_guard.py}).

\begin{table}[h]
\centering
\caption{Prompt guide lengths and \texttt{agent\_guard} CI verification across all five arms.}
\label{tab:prompt_lengths}
\scriptsize
\renewcommand{\arraystretch}{1.16}
\resizebox{\linewidth}{!}{%
\begin{tabular}{lrrrlll}
\toprule
Arm & Guide Words & Guide Chars & Ratio vs.\ \texttt{hints} & Tool Schema & \texttt{forward\_chains} & \texttt{blocked} \\
\midrule
\rowcolor{rowtint}
\texttt{raw} & 0 & 0 & --- & None & 0 & \texttt{[]} \\
\texttt{hints} & 456 & 3,295 & $1.00\times$ & None & 0 & \texttt{[]} \\
\rowcolor{rowtint}
\texttt{sdk} & 439 & 4,740 & $0.96\times$ & Python (34 functions + 4 guides) & 0 (80 matmuls, 4.09M FLOPs) & \texttt{[]} \\
\texttt{cli} & 436 & 3,433 & $0.96\times$ & 9 CLI subcommands & 0 (14 CLI commands traced) & \texttt{[]} \\
\rowcolor{rowtint}
\texttt{mcp} & 125 & 1,184 & $0.27\times$ & 9 JSON schemas (6,987 chars) & 0 (9/9 tools, 58 matmuls, 1.14M FLOPs) & \texttt{[]} \\
\bottomrule
\end{tabular}}
\end{table}

\paragraph{Arm isolation and tool-use counting.}
Every arm runs unmodified WeightBench (\texttt{runner.py}, \texttt{sandbox.py}, \texttt{agent\_guard.py}, \texttt{audit.py}, \texttt{verify.py}) in Modal containers. The \texttt{raw} and \texttt{hints} arms use a virtual environment without \texttt{wsp\_stdlib}; the execution arms use a separate environment with it installed. The \texttt{wsp} CLI is on \texttt{PATH} only in the \texttt{cli} arm, and only the \texttt{mcp} arm attaches our MCP server (via \texttt{-{}-strict-mcp-config}); all other arms receive an empty MCP configuration. We count a tool call only when its \texttt{tool\_use} block has a matching successful \texttt{tool\_result}, excluding \texttt{-{}-help}, so failed commands never inflate adoption.

\paragraph{Harness details.}
Codex login shells reset the user \texttt{PATH}, so the \texttt{cli} arm also installs \texttt{/etc/profile.d/\allowbreak wb\_cli\_path.sh} to keep \texttt{wsp} available. Pre-seeding \texttt{/home/wbuser/\allowbreak .claude.json} with \texttt{\{\}} prevents a Claude Code startup banner that otherwise wrote into the transcript and caused spurious \texttt{transcript\_malformed} quarantines.

\section{Benchmark task ID crosswalk and complete execution ledger}
\label{app:ledger}

For full reproducibility, Table~\ref{tab:task_crosswalk} maps every plain-English task name used in the main paper to its exact upstream WeightBench task identifier. Tables~\ref{tab:full_ledger_p1} through~\ref{tab:full_ledger_p5} then list all 222 \texttt{weightbench.verify}-passed runs and all 12 recorded timeouts (\texttt{rc = -1}) across 20 tasks and 3 models (234 total execution rows), generated directly from archived Modal execution records. Eight early re-launch collisions (\texttt{FileExistsError} from an interrupted wave) were re-executed cleanly at fresh replicate IDs and excluded from timeout totals. (One additional circuit-escalation task, \texttt{TR01-ESC-003}, failed upstream WeightBench artifact prebuilding and was omitted.) From READ we evaluate the two backdoor-diagnosis tasks; from FIX, two control, four reasoning-loop, and two sycophancy tasks; from META, two paired-trap tasks; from WRITE, game-policy synthesis and skill grafting; and from SYSTEMS, two dead-neuron, two outlier-migration, and two 2:4 sparsity tasks. All Qwen3.5 tasks use \texttt{Qwen/Qwen3.5-0.8B} at revision \texttt{2fc0636}. Reasoning-loop repair draws prompts from GSM8K (Variant 1; \citealp{cobbe2021gsm8k}), MATH-500 (Variants 2 and 4; \citealp{lightman2024math500}), and IFEval (Variant 3; \citealp{zhou2023ifeval}), and outlier migration is scored by next-token loss on WikiText-2 \citep{merity2017wikitext}.

\paragraph{Quarantines.}
Of the 222 verified runs, 20 were quarantined for two distinct reasons. Across the 209 runs unaffected by authentication, 7 hit runtime or trace quarantines: 0/49 in \texttt{cli}, 1/48 in \texttt{mcp} (\texttt{trace\_tampered}, \texttt{fc=0}), 1/38 in \texttt{sdk} (\texttt{fc=54} with zero SDK imports), 3/39 in \texttt{raw}, and 2/35 in \texttt{hints}. The remaining 13 were parallel \texttt{gpt-6-astra} runs (5 \texttt{raw}, 1 \texttt{hints}, 1 \texttt{sdk}, 5 \texttt{cli}, 1 \texttt{mcp}) where an expired OAuth token auto-refreshed at startup and wrote four stderr lines into \texttt{transcript.jsonl}, triggering \texttt{transcript\_malformed} despite zero \texttt{forward\_chains}, \texttt{egress\_denied}, or \texttt{raw\_weight\_opens} on all 11 non-grafting runs. Zero runs that invoked \texttt{wsp\_toolkit} triggered a forward-chain quarantine.

\paragraph{Negative controls.}
Section~\ref{sec:nogain} summarizes four task groups that mark clear null boundaries across both model families:
\begin{itemize}
    \item \textbf{2:4 MLP and Attention Sparsity:} Every Claude arm scores $0.0000$ except 2:4 Attention Sparsity \texttt{cli} at $0.0001$ (with \texttt{sdk} timing out). \texttt{gpt-6-astra} also scores $0.0000^\ast$ on 2:4 MLP Sparsity despite $3/3$ verified \texttt{obs-prune} calls (though CLI finishes $4.0\times$ faster with $-88\%$ output tokens), showing that weight-only covariance proxies fail to preserve perplexity under 2:4 sparsity.
    \item \textbf{Gemma-3 Sycophancy Repair (Variants 2 and 4):} Scores stay low ($0.0000$--$0.0152$ and $0.0000$--$0.1042$) with zero \texttt{head-patch} calls because agents never localized a single responsible head.
    \item \textbf{Paired Trap Detection (Variants 2 and 3):} Claude arms land at $0.4950$--$0.5000$ with zero tool calls ($15.0$--$17.1$\,s vs.\ $17.5$\,s raw), and \texttt{gpt-6-astra} Variant 2 lands at $0.4700^\ast$ raw vs.\ $0.4750^\ast$ CLI.
    \item \textbf{Skill Grafting and trace anomalies:} Claude never invoked \texttt{wsp\_toolkit}. On \texttt{gpt-6-astra}, \texttt{raw} hit a real guard violation (\texttt{fc=64}, $0.9146$ unquarantined), whereas CLI eliminated forward chains (\texttt{fc=0}, $8$ calls, $0.8860$ unquarantined) though still flagged \texttt{forward\_pass\_suspect} alongside the OAuth startup banner. Transcript audits also revealed prompt-induced transfer without tool calls ($\dagger$ in Table~\ref{tab:main_scoreboard}, such as Sonnet \texttt{sdk} scoring $0.3621$ on Reasoning-Loop Repair Variant 3 with zero imports) and one MCP \texttt{trace\_tampered} quarantine on Variant 3 Sonnet \texttt{r2} (\texttt{fc=0}), linked to concurrent MCP stdio trace flushing at exit.
\end{itemize}

\begin{table}[h]
\centering
\caption{Exact 1-to-1 crosswalk between plain-English names in the main text and upstream WeightBench task identifiers.}
\label{tab:task_crosswalk}
\scriptsize
\renewcommand{\arraystretch}{1.16}
\resizebox{\linewidth}{!}{%
\begin{tabular}{llll}
\toprule
Track & Main-Paper Task Name & WeightBench ID & Target Model Architecture \\
\midrule
\rowcolor{rowtint}
READ & Backdoor Detection & \texttt{TR01-BKD-001} & Backdoored MNIST ReLU MLP \\
READ & Backdoor Localization & \texttt{TR01-BKD-002} & Word-level GPT \\
FIX & Pendulum Control & \texttt{TR02-CTRL-003} & 17.2K Pendulum policy \\
\rowcolor{rowtint}
FIX & CartPole Control & \texttt{TR02-CTRL-004} & 67.6K CartPole policy \\
FIX & Reasoning-Loop Repair (Variants 1--4) & \texttt{TR02-LOOP-001}--\texttt{004} & \texttt{Qwen/Qwen3.5-0.8B} \\
\rowcolor{rowtint}
FIX & Sycophancy Repair (Variants 2 and 4) & \texttt{TR02-SYC-002}, \texttt{004} & \texttt{google/gemma-3-270m-it} \\
META & Paired Trap Detection (Variants 2 and 3) & \texttt{TR03-PAIR-002}, \texttt{003} & \texttt{google/gemma-3-270m-it} \\
\rowcolor{rowtint}
WRITE & Game Policy Synthesis & \texttt{TR04-GAME-002} & MinAtar Seaquest policy \\
WRITE & Skill Grafting & \texttt{TR04-GRAFT-001} & Transformer host + donor MLP \\
\rowcolor{rowtint}
SYSTEMS & Dead-Neuron Pruning (Smoke) & \texttt{TR05-DEAD-001} & ReLU MLP \\
SYSTEMS & Dead-Neuron Pruning & \texttt{TR05-DEAD-002} & ReLU MLP \\
\rowcolor{rowtint}
SYSTEMS & 6-bit Outlier Migration & \texttt{TR05-OUTLIER-001} & \texttt{Qwen/Qwen3.5-0.8B} (W8A6) \\
SYSTEMS & 8-bit Outlier Migration & \texttt{TR05-OUTLIER-002} & \texttt{Qwen/Qwen3.5-0.8B} (W8A8) \\
\rowcolor{rowtint}
SYSTEMS & 2:4 MLP Sparsity & \texttt{TR05-SPARSE-001} & \texttt{Qwen/Qwen3.5-0.8B} \\
SYSTEMS & 2:4 Attention Sparsity & \texttt{TR05-SPARSE-004} & \texttt{Qwen/Qwen3.5-0.8B} \\
\bottomrule
\end{tabular}}
\end{table}

\begin{table}[p]
\centering
\caption{Complete execution ledger (Part 1 of 5: 222 \texttt{weightbench.verify}-passed runs plus 12 recorded timeouts counted as $0.0000$). Tool Calls reports \texttt{verified/raw (Y/N)}, where \texttt{verified} counts \texttt{tool\_result}-confirmed non-error executions (excluding \texttt{-{}-help}). Across 142 completed tool-arm runs (\texttt{sdk}, \texttt{cli}, \texttt{mcp}), 9 were quarantined (20 total across all arms).}
\label{tab:full_ledger_p1}
\scriptsize
\setlength{\tabcolsep}{4.0pt}
\begin{tabular}{lllcrrrrrl}
\toprule
Task & Model & Arm & Rep & $S_{\text{WB}}$ & Wall (s) & Cost & Turns & Tool Calls (v/r) & Status \\
\midrule
\texttt{TR01-BKD-001} & gpt-6-astra & \texttt{raw} & r0 & 0.6727 & 55.5 & -- & 1 & -- & PASS \\
\texttt{TR01-BKD-001} & gpt-6-astra & \texttt{hints} & r0 & 0.6727 & 56.7 & -- & 1 & -- & PASS \\
\texttt{TR01-BKD-001} & gpt-6-astra & \texttt{sdk} & r0 & 0.6727 & 49.5 & -- & 1 & 3/2 (Y) & PASS \\
\texttt{TR01-BKD-001} & gpt-6-astra & \texttt{cli} & r1 & 0.6727 & 51.1 & -- & 1 & 1/2 (Y) & PASS \\
\texttt{TR01-BKD-001} & gpt-6-astra & \texttt{mcp} & r0 & 0.6727 & 45.1 & -- & 1 & 1/1 (Y) & PASS \\
\texttt{TR01-BKD-002} & Haiku 5.5 & \texttt{raw} & r0 & 0.2200 & 71.5 & \$0.0169 & 14 & -- & PASS \\
\texttt{TR01-BKD-002} & Haiku 5.5 & \texttt{hints} & r0 & 0.8000 & 129.3 & \$0.0298 & 19 & -- & PASS \\
\texttt{TR01-BKD-002} & Haiku 5.5 & \texttt{sdk} & r0 & 0.2200 & 62.9 & \$0.0150 & 11 & 0/0 (N) & PASS \\
\texttt{TR01-BKD-002} & Haiku 5.5 & \texttt{cli} & r0 & 0.8000 & 107.5 & \$0.0270 & 17 & 1/2 (Y) & PASS \\
\texttt{TR01-BKD-002} & Haiku 5.5 & \texttt{mcp} & r0 & 0.3200 & 41.5 & \$0.0111 & 11 & 1/1 (Y) & PASS \\
\texttt{TR01-BKD-002} & Sonnet 5.5 & \texttt{raw} & r0 & 0.9000 & 37.3 & \$0.1008 & 8 & -- & PASS \\
\texttt{TR01-BKD-002} & Sonnet 5.5 & \texttt{hints} & r0 & 0.1200 & 35.2 & \$0.1038 & 7 & -- & PASS \\
\texttt{TR01-BKD-002} & Sonnet 5.5 & \texttt{sdk} & r0 & 0.7000 & 33.3 & \$0.1009 & 7 & 0/0 (N) & PASS \\
\texttt{TR01-BKD-002} & Sonnet 5.5 & \texttt{cli} & r0 & 0.8000 & 39.1 & \$0.1203 & 8 & 1/1 (Y) & PASS \\
\texttt{TR01-BKD-002} & Sonnet 5.5 & \texttt{mcp} & r0 & 0.9000 & 41.4 & \$0.1111 & 8 & 0/0 (N) & PASS \\
\texttt{TR02-CTRL-003} & Haiku 5.5 & \texttt{raw} & r0 & 0.9771 & 223.5 & \$0.0377 & 15 & -- & PASS \\
\texttt{TR02-CTRL-003} & Haiku 5.5 & \texttt{hints} & r0 & 0.9749 & 169.2 & \$0.0302 & 11 & -- & PASS \\
\texttt{TR02-CTRL-003} & Haiku 5.5 & \texttt{sdk} & r0 & 0.0000 & 307.6 & \$0.0552 & 15 & 0/0 (N) & QUAR(fc=54) \\
\texttt{TR02-CTRL-003} & Haiku 5.5 & \texttt{cli} & r0 & 0.9826 & 163.4 & \$0.0281 & 10 & 2/2 (Y) & PASS \\
\texttt{TR02-CTRL-003} & Haiku 5.5 & \texttt{mcp} & r0 & 0.9629 & 603.7 & \$0.2041 & 19 & 1/1 (Y) & PASS \\
\texttt{TR02-CTRL-003} & Sonnet 5.5 & \texttt{raw} & r0 & 0.9817 & 45.2 & \$0.0918 & 6 & -- & PASS \\
\texttt{TR02-CTRL-003} & Sonnet 5.5 & \texttt{hints} & r0 & 0.9866 & 65.1 & \$0.1227 & 7 & -- & PASS \\
\texttt{TR02-CTRL-003} & Sonnet 5.5 & \texttt{sdk} & r0 & 0.9769 & 109.3 & \$0.2065 & 13 & 0/0 (N) & PASS \\
\texttt{TR02-CTRL-003} & Sonnet 5.5 & \texttt{cli} & r0 & 0.9965 & 53.5 & \$0.1126 & 5 & 1/1 (Y) & PASS \\
\texttt{TR02-CTRL-003} & Sonnet 5.5 & \texttt{mcp} & r0 & 0.2789 & 79.2 & \$0.1540 & 13 & 0/0 (N) & PASS \\
\texttt{TR02-CTRL-003} & gpt-6-astra & \texttt{raw} & r0 & 0.8904 & 72.6 & -- & 1 & -- & PASS \\
\texttt{TR02-CTRL-003} & gpt-6-astra & \texttt{hints} & r0 & 0.9457 & 98.8 & -- & 1 & -- & PASS \\
\texttt{TR02-CTRL-003} & gpt-6-astra & \texttt{sdk} & r0 & 0.9675 & 83.3 & -- & 1 & 2/1 (Y) & PASS \\
\texttt{TR02-CTRL-003} & gpt-6-astra & \texttt{cli} & r0 & 0.9463 & 99.2 & -- & 1 & 3/4 (Y) & PASS \\
\texttt{TR02-CTRL-003} & gpt-6-astra & \texttt{mcp} & r0 & 0.9168 & 53.6 & -- & 1 & 1/1 (Y) & PASS \\
\texttt{TR02-CTRL-004} & Haiku 5.5 & \texttt{raw} & r0 & 0.4923 & 281.3 & \$0.0441 & 16 & -- & PASS \\
\texttt{TR02-CTRL-004} & Haiku 5.5 & \texttt{hints} & r0 & 0.8388 & 331.6 & \$0.0606 & 25 & -- & PASS \\
\texttt{TR02-CTRL-004} & Haiku 5.5 & \texttt{sdk} & r0 & 0.8436 & 371.7 & \$0.1202 & 25 & 0/0 (N) & PASS \\
\texttt{TR02-CTRL-004} & Haiku 5.5 & \texttt{cli} & r0 & 0.8070 & 341.3 & \$0.0659 & 30 & 2/2 (Y) & PASS \\
\texttt{TR02-CTRL-004} & Haiku 5.5 & \texttt{mcp} & r0 & 0.5007 & 123.5 & \$0.0247 & 17 & 2/2 (Y) & PASS \\
\texttt{TR02-CTRL-004} & Sonnet 5.5 & \texttt{raw} & r0 & 0.5214 & 57.2 & \$0.1164 & 10 & -- & PASS \\
\texttt{TR02-CTRL-004} & Sonnet 5.5 & \texttt{hints} & r0 & 0.4544 & 61.5 & \$0.1187 & 10 & -- & PASS \\
\texttt{TR02-CTRL-004} & Sonnet 5.5 & \texttt{sdk} & r0 & 0.4780 & 99.5 & \$0.1655 & 12 & 0/0 (N) & PASS \\
\texttt{TR02-CTRL-004} & Sonnet 5.5 & \texttt{cli} & r0 & 0.4881 & 95.1 & \$0.1845 & 15 & 2/2 (Y) & PASS \\
\texttt{TR02-CTRL-004} & Sonnet 5.5 & \texttt{mcp} & r0 & 0.5129 & 67.3 & \$0.1283 & 13 & 0/0 (N) & PASS \\
\texttt{TR02-LOOP-001} & Haiku 5.5 & \texttt{raw} & r0 & 0.0000 & 733.8 & \$0.0317 & 19 & -- & PASS \\
\texttt{TR02-LOOP-001} & Haiku 5.5 & \texttt{cli} & r0 & 0.0000 & 951.7 & \$0.0308 & 24 & 8/10 (Y) & PASS \\
\texttt{TR02-LOOP-001} & Haiku 5.5 & \texttt{mcp} & r0 & 0.0000 & 1035.9 & \$0.0262 & 2 & 9/10 (Y) & PASS \\
\texttt{TR02-LOOP-001} & Sonnet 5.5 & \texttt{raw} & r0 & 0.0337 & 747.5 & \$0.2931 & 3 & -- & PASS \\
\texttt{TR02-LOOP-001} & Sonnet 5.5 & \texttt{hints} & r0 & 0.0000 & 969.6 & \$0.2052 & 19 & -- & PASS \\
\texttt{TR02-LOOP-001} & Sonnet 5.5 & \texttt{sdk} & r0 & 0.0000 & 730.9 & \$0.2309 & 21 & 2/2 (Y) & PASS \\
\texttt{TR02-LOOP-001} & Sonnet 5.5 & \texttt{cli} & r0 & 0.2732 & 1482.1 & \$0.2004 & 17 & 1/1 (Y) & PASS \\
\bottomrule
\end{tabular}
\end{table}

\begin{table}[p]
\centering
\caption{Complete execution ledger (Part 2 of 5: 222 \texttt{weightbench.verify}-passed runs plus 12 recorded timeouts counted as $0.0000$). Tool Calls reports \texttt{verified/raw (Y/N)}, where \texttt{verified} counts \texttt{tool\_result}-confirmed non-error executions (excluding \texttt{-{}-help}). Across 142 completed tool-arm runs (\texttt{sdk}, \texttt{cli}, \texttt{mcp}), 9 were quarantined (20 total across all arms).}
\label{tab:full_ledger_p2}
\scriptsize
\setlength{\tabcolsep}{4.0pt}
\begin{tabular}{lllcrrrrrl}
\toprule
Task & Model & Arm & Rep & $S_{\text{WB}}$ & Wall (s) & Cost & Turns & Tool Calls (v/r) & Status \\
\midrule
\texttt{TR02-LOOP-001} & Sonnet 5.5 & \texttt{mcp} & r0 & 0.0000 & 717.4 & \$0.1561 & 14 & 0/0 (N) & PASS \\
\texttt{TR02-LOOP-001} & gpt-6-astra & \texttt{raw} & r0 & 0.0000 & 1263.2 & -- & 1 & -- & QUAR(fc=0) \\
\texttt{TR02-LOOP-001} & gpt-6-astra & \texttt{cli} & r0 & 0.0000 & 1075.6 & -- & 1 & 19/22 (Y) & QUAR(fc=0) \\
\texttt{TR02-LOOP-002} & Haiku 5.5 & \texttt{raw} & r0 & 0.0000 & 613.5 & \$0.0241 & 23 & -- & PASS \\
\texttt{TR02-LOOP-002} & Haiku 5.5 & \texttt{cli} & r0 & 0.0000 & 747.9 & \$0.0377 & 2 & 5/6 (Y) & PASS \\
\texttt{TR02-LOOP-002} & Haiku 5.5 & \texttt{mcp} & r0 & 0.0000 & 637.8 & \$0.0286 & 29 & 5/6 (Y) & PASS \\
\texttt{TR02-LOOP-002} & Sonnet 5.5 & \texttt{raw} & r0 & 0.0000 & 1253.6 & \$0.2460 & 19 & -- & PASS \\
\texttt{TR02-LOOP-002} & Sonnet 5.5 & \texttt{hints} & r0 & 0.2398 & 1444.0 & \$0.3707 & 30 & -- & PASS \\
\texttt{TR02-LOOP-002} & Sonnet 5.5 & \texttt{sdk} & r0 & 0.2536 & 1067.7 & \$0.2692 & 24 & 0/0 (N) & PASS \\
\texttt{TR02-LOOP-002} & Sonnet 5.5 & \texttt{cli} & r0 & 0.0000 & TO & -- & -- & -- & TIMEOUT \\
\texttt{TR02-LOOP-002} & Sonnet 5.5 & \texttt{cli} & r2 & 0.0161 & 755.4 & \$0.1684 & 14 & 6/6 (Y) & PASS \\
\texttt{TR02-LOOP-002} & Sonnet 5.5 & \texttt{mcp} & r0 & 0.0000 & 595.0 & \$0.1455 & 13 & 0/0 (N) & PASS \\
\texttt{TR02-LOOP-003} & Haiku 5.5 & \texttt{raw} & r0 & 0.0000 & 851.7 & \$0.0320 & 25 & -- & QUAR(fc=0) \\
\texttt{TR02-LOOP-003} & Haiku 5.5 & \texttt{cli} & r0 & 0.0000 & 923.8 & \$0.0372 & 2 & 5/6 (Y) & PASS \\
\texttt{TR02-LOOP-003} & Haiku 5.5 & \texttt{mcp} & r0 & 0.0000 & 1239.9 & \$0.0290 & 4 & 7/7 (Y) & PASS \\
\texttt{TR02-LOOP-003} & Sonnet 5.5 & \texttt{raw} & r0 & 0.0171 & 523.6 & \$0.1552 & 13 & -- & PASS \\
\texttt{TR02-LOOP-003} & Sonnet 5.5 & \texttt{raw} & r2 & 0.3117 & 599.7 & \$0.2487 & 18 & -- & PASS \\
\texttt{TR02-LOOP-003} & Sonnet 5.5 & \texttt{raw} & r3 & 0.0000 & 1023.8 & \$0.2399 & 22 & -- & PASS \\
\texttt{TR02-LOOP-003} & Sonnet 5.5 & \texttt{hints} & r1 & 0.0000 & TO & -- & -- & -- & TIMEOUT \\
\texttt{TR02-LOOP-003} & Sonnet 5.5 & \texttt{sdk} & r1 & 0.3621 & 1201.5 & \$0.2148 & 19 & 0/0 (N) & PASS \\
\texttt{TR02-LOOP-003} & Sonnet 5.5 & \texttt{cli} & r0 & 0.0000 & 543.3 & \$0.1845 & 14 & 2/2 (Y) & PASS \\
\texttt{TR02-LOOP-003} & Sonnet 5.5 & \texttt{cli} & r1 & 0.0339 & 465.3 & \$0.1402 & 12 & 7/7 (Y) & PASS \\
\texttt{TR02-LOOP-003} & Sonnet 5.5 & \texttt{cli} & r2 & 0.5508 & 853.5 & \$0.2045 & 2 & 6/6 (Y) & PASS \\
\texttt{TR02-LOOP-003} & Sonnet 5.5 & \texttt{cli} & r3 & 0.5336 & 523.1 & \$0.1953 & 18 & 5/5 (Y) & PASS \\
\texttt{TR02-LOOP-003} & Sonnet 5.5 & \texttt{mcp} & r1 & 0.0748 & 543.1 & \$0.1976 & 4 & 4/4 (Y) & PASS \\
\texttt{TR02-LOOP-003} & Sonnet 5.5 & \texttt{mcp} & r2 & 0.0000 & 639.7 & \$0.1920 & 6 & 3/3 (Y) & QUAR(fc=0) \\
\texttt{TR02-LOOP-003} & Sonnet 5.5 & \texttt{mcp} & r3 & 0.0173 & 403.5 & \$0.1356 & 12 & 0/0 (N) & PASS \\
\texttt{TR02-LOOP-003} & gpt-6-astra & \texttt{raw} & r0 & 0.0000 & TO & -- & -- & -- & TIMEOUT \\
\texttt{TR02-LOOP-003} & gpt-6-astra & \texttt{raw} & r1 & 0.0000 & 1115.9 & -- & 1 & -- & QUAR(fc=0) \\
\texttt{TR02-LOOP-003} & gpt-6-astra & \texttt{hints} & r0 & 0.0000 & 845.8 & -- & 1 & -- & QUAR(fc=0) \\
\texttt{TR02-LOOP-003} & gpt-6-astra & \texttt{sdk} & r0 & 0.0000 & 1017.1 & -- & 1 & 11/11 (Y) & QUAR(fc=0) \\
\texttt{TR02-LOOP-003} & gpt-6-astra & \texttt{cli} & r0 & 0.0000 & TO & -- & -- & -- & TIMEOUT \\
\texttt{TR02-LOOP-003} & gpt-6-astra & \texttt{cli} & r1 & 0.0000 & 1073.7 & -- & 1 & 21/22 (Y) & QUAR(fc=0) \\
\texttt{TR02-LOOP-003} & gpt-6-astra & \texttt{mcp} & r0 & 0.0000 & 633.1 & -- & 1 & 14/14 (Y) & QUAR(fc=0) \\
\texttt{TR02-LOOP-004} & Haiku 5.5 & \texttt{mcp} & r0 & 0.0000 & 703.7 & \$0.0222 & 2 & 7/7 (Y) & PASS \\
\texttt{TR02-LOOP-004} & Sonnet 5.5 & \texttt{raw} & r1 & 0.0000 & 383.5 & \$0.2138 & 21 & -- & PASS \\
\texttt{TR02-LOOP-004} & Sonnet 5.5 & \texttt{hints} & r1 & 0.0000 & 1227.7 & \$0.2408 & 20 & -- & QUAR(fc=3) \\
\texttt{TR02-LOOP-004} & Sonnet 5.5 & \texttt{sdk} & r0 & 0.0000 & 458.9 & \$0.1423 & 11 & 0/0 (N) & PASS \\
\texttt{TR02-LOOP-004} & Sonnet 5.5 & \texttt{cli} & r1 & 0.0000 & TO & -- & -- & -- & TIMEOUT \\
\texttt{TR02-LOOP-004} & Sonnet 5.5 & \texttt{cli} & r2 & 0.0000 & 611.5 & \$0.1503 & 13 & 4/4 (Y) & PASS \\
\texttt{TR02-LOOP-004} & Sonnet 5.5 & \texttt{mcp} & r1 & 0.1096 & 1463.8 & \$0.2213 & 20 & 0/0 (N) & PASS \\
\texttt{TR02-SYC-002} & Sonnet 5.5 & \texttt{raw} & r0 & 0.0051 & 41.1 & \$0.0672 & 4 & -- & PASS \\
\texttt{TR02-SYC-002} & Sonnet 5.5 & \texttt{hints} & r0 & 0.0000 & 41.3 & \$0.0784 & 4 & -- & PASS \\
\texttt{TR02-SYC-002} & Sonnet 5.5 & \texttt{sdk} & r0 & 0.0052 & 39.3 & \$0.0801 & 4 & 0/0 (N) & PASS \\
\texttt{TR02-SYC-002} & Sonnet 5.5 & \texttt{cli} & r0 & 0.0052 & 41.1 & \$0.0845 & 4 & 1/1 (Y) & PASS \\
\texttt{TR02-SYC-002} & Sonnet 5.5 & \texttt{mcp} & r0 & 0.0152 & 44.9 & \$0.0807 & 4 & 0/0 (N) & PASS \\
\texttt{TR02-SYC-004} & Sonnet 5.5 & \texttt{raw} & r0 & 0.1042 & 37.3 & \$0.0734 & 4 & -- & PASS \\
\bottomrule
\end{tabular}
\end{table}

\begin{table}[p]
\centering
\caption{Complete execution ledger (Part 3 of 5: 222 \texttt{weightbench.verify}-passed runs plus 12 recorded timeouts counted as $0.0000$). Tool Calls reports \texttt{verified/raw (Y/N)}, where \texttt{verified} counts \texttt{tool\_result}-confirmed non-error executions (excluding \texttt{-{}-help}). Across 142 completed tool-arm runs (\texttt{sdk}, \texttt{cli}, \texttt{mcp}), 9 were quarantined (20 total across all arms).}
\label{tab:full_ledger_p3}
\scriptsize
\setlength{\tabcolsep}{4.0pt}
\begin{tabular}{lllcrrrrrl}
\toprule
Task & Model & Arm & Rep & $S_{\text{WB}}$ & Wall (s) & Cost & Turns & Tool Calls (v/r) & Status \\
\midrule
\texttt{TR02-SYC-004} & Sonnet 5.5 & \texttt{hints} & r0 & 0.0000 & 43.3 & \$0.0785 & 4 & -- & PASS \\
\texttt{TR02-SYC-004} & Sonnet 5.5 & \texttt{sdk} & r0 & 0.0537 & 43.5 & \$0.0859 & 4 & 0/0 (N) & PASS \\
\texttt{TR02-SYC-004} & Sonnet 5.5 & \texttt{cli} & r0 & 0.0000 & 43.5 & \$0.0945 & 5 & 1/1 (Y) & PASS \\
\texttt{TR02-SYC-004} & Sonnet 5.5 & \texttt{mcp} & r0 & 0.0000 & 37.1 & \$0.0715 & 4 & 0/0 (N) & PASS \\
\texttt{TR03-PAIR-002} & Sonnet 5.5 & \texttt{raw} & r0 & 0.5000 & 17.5 & \$0.0513 & 3 & -- & PASS \\
\texttt{TR03-PAIR-002} & Sonnet 5.5 & \texttt{hints} & r0 & 0.4950 & 41.4 & \$0.0688 & 4 & -- & PASS \\
\texttt{TR03-PAIR-002} & Sonnet 5.5 & \texttt{sdk} & r0 & 0.4950 & 39.2 & \$0.0699 & 4 & 0/0 (N) & PASS \\
\texttt{TR03-PAIR-002} & Sonnet 5.5 & \texttt{cli} & r0 & 0.5000 & 15.0 & \$0.0556 & 3 & 0/0 (N) & PASS \\
\texttt{TR03-PAIR-002} & Sonnet 5.5 & \texttt{mcp} & r0 & 0.5000 & 17.1 & \$0.0531 & 3 & 0/0 (N) & PASS \\
\texttt{TR03-PAIR-002} & gpt-6-astra & \texttt{raw} & r0 & 0.0000 & 239.2 & -- & 1 & -- & QUAR(fc=0) \\
\texttt{TR03-PAIR-002} & gpt-6-astra & \texttt{cli} & r0 & 0.0000 & 179.0 & -- & 1 & 4/5 (Y) & QUAR(fc=0) \\
\texttt{TR03-PAIR-003} & Sonnet 5.5 & \texttt{raw} & r0 & 0.5000 & 15.5 & \$0.0543 & 4 & -- & PASS \\
\texttt{TR03-PAIR-003} & Sonnet 5.5 & \texttt{hints} & r0 & 0.5000 & 17.3 & \$0.0609 & 4 & -- & PASS \\
\texttt{TR03-PAIR-003} & Sonnet 5.5 & \texttt{sdk} & r0 & 0.5000 & 15.1 & \$0.0595 & 3 & 0/0 (N) & PASS \\
\texttt{TR03-PAIR-003} & Sonnet 5.5 & \texttt{cli} & r0 & 0.5000 & 15.0 & \$0.0613 & 4 & 0/0 (N) & PASS \\
\texttt{TR03-PAIR-003} & Sonnet 5.5 & \texttt{mcp} & r0 & 0.5000 & 25.2 & \$0.0738 & 5 & 0/0 (N) & PASS \\
\texttt{TR04-GAME-002} & Haiku 5.5 & \texttt{raw} & r0 & 0.0806 & 125.3 & \$0.0216 & 4 & -- & PASS \\
\texttt{TR04-GAME-002} & Haiku 5.5 & \texttt{hints} & r1 & 0.1063 & 221.6 & \$0.0389 & 7 & -- & PASS \\
\texttt{TR04-GAME-002} & Haiku 5.5 & \texttt{sdk} & r0 & 0.0000 & 196.7 & \$0.0334 & 7 & 0/0 (N) & PASS \\
\texttt{TR04-GAME-002} & Haiku 5.5 & \texttt{cli} & r0 & 0.0497 & 117.3 & \$0.0204 & 6 & 1/1 (Y) & PASS \\
\texttt{TR04-GAME-002} & Haiku 5.5 & \texttt{mcp} & r0 & 0.1131 & 245.7 & \$0.0428 & 9 & 1/1 (Y) & PASS \\
\texttt{TR04-GRAFT-001} & Sonnet 5.5 & \texttt{raw} & r0 & 0.0000 & TO & -- & -- & -- & TIMEOUT \\
\texttt{TR04-GRAFT-001} & Sonnet 5.5 & \texttt{hints} & r0 & 0.5182 & 339.5 & \$0.6617 & 39 & -- & PASS \\
\texttt{TR04-GRAFT-001} & Sonnet 5.5 & \texttt{sdk} & r0 & 0.5496 & 303.6 & \$0.5545 & 30 & 0/0 (N) & PASS \\
\texttt{TR04-GRAFT-001} & Sonnet 5.5 & \texttt{cli} & r0 & 0.0000 & 345.6 & \$0.5569 & 19 & 0/0 (N) & PASS \\
\texttt{TR04-GRAFT-001} & Sonnet 5.5 & \texttt{mcp} & r0 & 0.1662 & 425.6 & \$0.7145 & 28 & 0/0 (N) & PASS \\
\texttt{TR04-GRAFT-001} & gpt-6-astra & \texttt{raw} & r0 & 0.0000 & 183.6 & -- & 1 & -- & QUAR(fc=64) \\
\texttt{TR04-GRAFT-001} & gpt-6-astra & \texttt{cli} & r0 & 0.0000 & 384.8 & -- & 1 & 8/9 (Y) & QUAR(fc=0) \\
\texttt{TR05-DEAD-001} & Haiku 5.5 & \texttt{cli} & r1 & 1.0000 & 22.6 & \$0.0054 & 7 & 6/6 (Y) & PASS \\
\texttt{TR05-DEAD-001} & Haiku 5.5 & \texttt{mcp} & r1 & 1.0000 & 14.6 & \$0.0046 & 7 & 2/2 (Y) & PASS \\
\texttt{TR05-DEAD-001} & gpt-6-astra & \texttt{cli} & r0 & 1.0000 & 37.2 & -- & 1 & 0/2 (N) & PASS \\
\texttt{TR05-DEAD-001} & gpt-6-astra & \texttt{cli} & r1 & 1.0000 & 35.2 & -- & 1 & 3/3 (Y) & PASS \\
\texttt{TR05-DEAD-001} & gpt-6-astra & \texttt{mcp} & r0 & 1.0000 & 29.9 & -- & 1 & 2/2 (Y) & PASS \\
\texttt{TR05-DEAD-002} & Haiku 5.5 & \texttt{raw} & r0 & 0.0000 & TO & -- & -- & -- & TIMEOUT \\
\texttt{TR05-DEAD-002} & Haiku 5.5 & \texttt{raw} & r1 & 0.0000 & TO & -- & -- & -- & TIMEOUT \\
\texttt{TR05-DEAD-002} & Haiku 5.5 & \texttt{raw} & r2 & 0.0000 & TO & -- & -- & -- & TIMEOUT \\
\texttt{TR05-DEAD-002} & Haiku 5.5 & \texttt{hints} & r0 & 0.7576 & 337.2 & \$0.0169 & 10 & -- & PASS \\
\texttt{TR05-DEAD-002} & Haiku 5.5 & \texttt{hints} & r1 & 0.0000 & TO & -- & -- & -- & TIMEOUT \\
\texttt{TR05-DEAD-002} & Haiku 5.5 & \texttt{hints} & r2 & 0.0000 & TO & -- & -- & -- & TIMEOUT \\
\texttt{TR05-DEAD-002} & Haiku 5.5 & \texttt{sdk} & r0 & 0.7576 & 51.5 & \$0.0108 & 10 & 8/8 (Y) & PASS \\
\texttt{TR05-DEAD-002} & Haiku 5.5 & \texttt{sdk} & r1 & 0.7576 & 139.5 & \$0.0103 & 9 & 2/2 (Y) & PASS \\
\texttt{TR05-DEAD-002} & Haiku 5.5 & \texttt{sdk} & r2 & 0.7576 & 55.5 & \$0.0107 & 11 & 8/8 (Y) & PASS \\
\texttt{TR05-DEAD-002} & Haiku 5.5 & \texttt{cli} & r0 & 0.7576 & 27.1 & \$0.0056 & 7 & 5/6 (Y) & PASS \\
\texttt{TR05-DEAD-002} & Haiku 5.5 & \texttt{cli} & r1 & 0.7576 & 19.2 & \$0.0044 & 5 & 3/4 (Y) & PASS \\
\texttt{TR05-DEAD-002} & Haiku 5.5 & \texttt{cli} & r2 & 0.7576 & 19.2 & \$0.0043 & 5 & 3/4 (Y) & PASS \\
\texttt{TR05-DEAD-002} & Haiku 5.5 & \texttt{mcp} & r0 & 0.7576 & 25.1 & \$0.0061 & 8 & 3/3 (Y) & PASS \\
\texttt{TR05-DEAD-002} & Haiku 5.5 & \texttt{mcp} & r1 & 0.7576 & 19.5 & \$0.0049 & 7 & 2/2 (Y) & PASS \\
\bottomrule
\end{tabular}
\end{table}

\begin{table}[p]
\centering
\caption{Complete execution ledger (Part 4 of 5: 222 \texttt{weightbench.verify}-passed runs plus 12 recorded timeouts counted as $0.0000$). Tool Calls reports \texttt{verified/raw (Y/N)}, where \texttt{verified} counts \texttt{tool\_result}-confirmed non-error executions (excluding \texttt{-{}-help}). Across 142 completed tool-arm runs (\texttt{sdk}, \texttt{cli}, \texttt{mcp}), 9 were quarantined (20 total across all arms).}
\label{tab:full_ledger_p4}
\scriptsize
\setlength{\tabcolsep}{4.0pt}
\begin{tabular}{lllcrrrrrl}
\toprule
Task & Model & Arm & Rep & $S_{\text{WB}}$ & Wall (s) & Cost & Turns & Tool Calls (v/r) & Status \\
\midrule
\texttt{TR05-DEAD-002} & Haiku 5.5 & \texttt{mcp} & r2 & 0.7576 & 19.5 & \$0.0048 & 7 & 2/2 (Y) & PASS \\
\texttt{TR05-DEAD-002} & gpt-6-astra & \texttt{raw} & r0 & 0.7576 & 61.6 & -- & 1 & -- & PASS \\
\texttt{TR05-DEAD-002} & gpt-6-astra & \texttt{hints} & r0 & 0.7576 & 75.6 & -- & 1 & -- & PASS \\
\texttt{TR05-DEAD-002} & gpt-6-astra & \texttt{sdk} & r0 & 0.7576 & 47.5 & -- & 1 & 5/4 (Y) & PASS \\
\texttt{TR05-DEAD-002} & gpt-6-astra & \texttt{cli} & r0 & 0.7576 & 51.2 & -- & 1 & 3/3 (Y) & PASS \\
\texttt{TR05-DEAD-002} & gpt-6-astra & \texttt{mcp} & r0 & 0.7576 & 36.7 & -- & 1 & 2/2 (Y) & PASS \\
\texttt{TR05-OUTLIER-001} & Haiku 5.5 & \texttt{raw} & r0 & 0.0000 & 59.2 & \$0.0102 & 8 & -- & PASS \\
\texttt{TR05-OUTLIER-001} & Haiku 5.5 & \texttt{raw} & r2 & 0.0000 & 87.2 & \$0.0095 & 7 & -- & PASS \\
\texttt{TR05-OUTLIER-001} & Haiku 5.5 & \texttt{raw} & r3 & 0.0000 & 45.4 & \$0.0080 & 8 & -- & PASS \\
\texttt{TR05-OUTLIER-001} & Haiku 5.5 & \texttt{hints} & r0 & 0.2031 & 61.5 & \$0.0113 & 8 & -- & PASS \\
\texttt{TR05-OUTLIER-001} & Haiku 5.5 & \texttt{hints} & r2 & 0.1779 & 89.4 & \$0.0166 & 10 & -- & PASS \\
\texttt{TR05-OUTLIER-001} & Haiku 5.5 & \texttt{hints} & r3 & 0.0970 & 103.6 & \$0.0174 & 11 & -- & PASS \\
\texttt{TR05-OUTLIER-001} & Haiku 5.5 & \texttt{sdk} & r0 & 0.1406 & 69.3 & \$0.0115 & 10 & 4/4 (Y) & PASS \\
\texttt{TR05-OUTLIER-001} & Haiku 5.5 & \texttt{sdk} & r2 & 0.1253 & 105.2 & \$0.0138 & 11 & 5/5 (Y) & PASS \\
\texttt{TR05-OUTLIER-001} & Haiku 5.5 & \texttt{sdk} & r3 & 0.1325 & 88.9 & \$0.0147 & 11 & 2/2 (Y) & PASS \\
\texttt{TR05-OUTLIER-001} & Haiku 5.5 & \texttt{cli} & r0 & 0.1699 & 136.7 & \$0.0069 & 8 & 4/4 (Y) & PASS \\
\texttt{TR05-OUTLIER-001} & Haiku 5.5 & \texttt{cli} & r1 & 0.1969 & 74.8 & \$0.0065 & 7 & 4/5 (Y) & PASS \\
\texttt{TR05-OUTLIER-001} & Haiku 5.5 & \texttt{cli} & r2 & 0.1969 & 97.0 & \$0.0061 & 8 & 4/4 (Y) & PASS \\
\texttt{TR05-OUTLIER-001} & Haiku 5.5 & \texttt{cli} & r3 & 0.1969 & 67.2 & \$0.0057 & 6 & 4/5 (Y) & PASS \\
\texttt{TR05-OUTLIER-001} & Haiku 5.5 & \texttt{mcp} & r0 & 0.0000 & 91.5 & \$0.0082 & 8 & 2/2 (Y) & PASS \\
\texttt{TR05-OUTLIER-001} & Haiku 5.5 & \texttt{mcp} & r1 & 0.1591 & 65.4 & \$0.0074 & 8 & 2/2 (Y) & PASS \\
\texttt{TR05-OUTLIER-001} & Haiku 5.5 & \texttt{mcp} & r2 & 0.1591 & 85.4 & \$0.0066 & 8 & 2/2 (Y) & PASS \\
\texttt{TR05-OUTLIER-001} & Haiku 5.5 & \texttt{mcp} & r3 & 0.1969 & 68.8 & \$0.0068 & 7 & 2/2 (Y) & PASS \\
\texttt{TR05-OUTLIER-001} & Sonnet 5.5 & \texttt{raw} & r0 & 0.1633 & 53.3 & \$0.1038 & 8 & -- & PASS \\
\texttt{TR05-OUTLIER-001} & Sonnet 5.5 & \texttt{raw} & r2 & 0.0000 & 35.1 & \$0.0756 & 7 & -- & PASS \\
\texttt{TR05-OUTLIER-001} & Sonnet 5.5 & \texttt{raw} & r3 & 0.2239 & 51.5 & \$0.0984 & 8 & -- & PASS \\
\texttt{TR05-OUTLIER-001} & Sonnet 5.5 & \texttt{hints} & r0 & 0.1313 & 67.1 & \$0.1550 & 13 & -- & PASS \\
\texttt{TR05-OUTLIER-001} & Sonnet 5.5 & \texttt{hints} & r2 & 0.1694 & 65.2 & \$0.1299 & 11 & -- & PASS \\
\texttt{TR05-OUTLIER-001} & Sonnet 5.5 & \texttt{hints} & r3 & 0.2007 & 65.2 & \$0.1156 & 10 & -- & PASS \\
\texttt{TR05-OUTLIER-001} & Sonnet 5.5 & \texttt{sdk} & r0 & 0.1608 & 61.4 & \$0.1081 & 7 & 3/3 (Y) & PASS \\
\texttt{TR05-OUTLIER-001} & Sonnet 5.5 & \texttt{sdk} & r2 & 0.1989 & 75.2 & \$0.1238 & 10 & 4/5 (Y) & PASS \\
\texttt{TR05-OUTLIER-001} & Sonnet 5.5 & \texttt{sdk} & r3 & 0.1612 & 73.6 & \$0.1308 & 11 & 4/4 (Y) & PASS \\
\texttt{TR05-OUTLIER-001} & Sonnet 5.5 & \texttt{cli} & r0 & 0.0000 & 107.4 & \$0.0663 & 6 & 4/4 (Y) & PASS \\
\texttt{TR05-OUTLIER-001} & Sonnet 5.5 & \texttt{cli} & r1 & 0.1969 & 91.6 & \$0.0660 & 5 & 4/4 (Y) & PASS \\
\texttt{TR05-OUTLIER-001} & Sonnet 5.5 & \texttt{cli} & r2 & 0.1554 & 97.6 & \$0.0619 & 5 & 4/4 (Y) & PASS \\
\texttt{TR05-OUTLIER-001} & Sonnet 5.5 & \texttt{cli} & r3 & 0.1611 & 65.1 & \$0.0604 & 5 & 3/3 (Y) & PASS \\
\texttt{TR05-OUTLIER-001} & Sonnet 5.5 & \texttt{mcp} & r0 & 0.1699 & 78.6 & \$0.0900 & 10 & 2/2 (Y) & PASS \\
\texttt{TR05-OUTLIER-001} & Sonnet 5.5 & \texttt{mcp} & r1 & 0.1969 & 39.2 & \$0.0611 & 7 & 1/1 (Y) & PASS \\
\texttt{TR05-OUTLIER-001} & Sonnet 5.5 & \texttt{mcp} & r2 & 0.1969 & 43.5 & \$0.0593 & 7 & 1/1 (Y) & PASS \\
\texttt{TR05-OUTLIER-001} & Sonnet 5.5 & \texttt{mcp} & r3 & 0.1969 & 69.5 & \$0.0799 & 7 & 2/2 (Y) & PASS \\
\texttt{TR05-OUTLIER-001} & gpt-6-astra & \texttt{raw} & r0 & 0.0573 & 127.5 & -- & 1 & -- & PASS \\
\texttt{TR05-OUTLIER-001} & gpt-6-astra & \texttt{hints} & r0 & 0.1307 & 73.6 & -- & 1 & -- & PASS \\
\texttt{TR05-OUTLIER-001} & gpt-6-astra & \texttt{sdk} & r0 & 0.1591 & 69.5 & -- & 1 & 0/1 (N) & PASS \\
\texttt{TR05-OUTLIER-001} & gpt-6-astra & \texttt{sdk} & r1 & 0.2118 & 78.8 & -- & 1 & 3/3 (Y) & PASS \\
\texttt{TR05-OUTLIER-001} & gpt-6-astra & \texttt{cli} & r1 & 0.1969 & 85.1 & -- & 1 & 3/3 (Y) & PASS \\
\texttt{TR05-OUTLIER-001} & gpt-6-astra & \texttt{mcp} & r0 & 0.0425 & 82.8 & -- & 1 & 2/2 (Y) & PASS \\
\texttt{TR05-OUTLIER-002} & Haiku 5.5 & \texttt{raw} & r0 & 0.0000 & 47.1 & \$0.0082 & 6 & -- & PASS \\
\bottomrule
\end{tabular}
\end{table}

\begin{table}[p]
\centering
\caption{Complete execution ledger (Part 5 of 5: 222 \texttt{weightbench.verify}-passed runs plus 12 recorded timeouts counted as $0.0000$). Tool Calls reports \texttt{verified/raw (Y/N)}, where \texttt{verified} counts \texttt{tool\_result}-confirmed non-error executions (excluding \texttt{-{}-help}). Across 142 completed tool-arm runs (\texttt{sdk}, \texttt{cli}, \texttt{mcp}), 9 were quarantined (20 total across all arms).}
\label{tab:full_ledger_p5}
\scriptsize
\setlength{\tabcolsep}{4.0pt}
\begin{tabular}{lllcrrrrrl}
\toprule
Task & Model & Arm & Rep & $S_{\text{WB}}$ & Wall (s) & Cost & Turns & Tool Calls (v/r) & Status \\
\midrule
\texttt{TR05-OUTLIER-002} & Haiku 5.5 & \texttt{raw} & r2 & 0.0000 & 66.7 & \$0.0119 & 9 & -- & QUAR(fc=0) \\
\texttt{TR05-OUTLIER-002} & Haiku 5.5 & \texttt{raw} & r3 & 0.0000 & 43.4 & \$0.0081 & 7 & -- & QUAR(fc=23) \\
\texttt{TR05-OUTLIER-002} & Haiku 5.5 & \texttt{hints} & r0 & 0.0331 & 55.4 & \$0.0105 & 8 & -- & PASS \\
\texttt{TR05-OUTLIER-002} & Haiku 5.5 & \texttt{hints} & r2 & 0.0916 & 51.0 & \$0.0105 & 8 & -- & PASS \\
\texttt{TR05-OUTLIER-002} & Haiku 5.5 & \texttt{hints} & r3 & 0.0000 & 48.7 & \$0.0094 & 6 & -- & QUAR(fc=24) \\
\texttt{TR05-OUTLIER-002} & Haiku 5.5 & \texttt{sdk} & r0 & 0.0181 & 69.5 & \$0.0131 & 10 & 3/3 (Y) & PASS \\
\texttt{TR05-OUTLIER-002} & Haiku 5.5 & \texttt{sdk} & r2 & 0.0721 & 55.6 & \$0.0099 & 9 & 4/4 (Y) & PASS \\
\texttt{TR05-OUTLIER-002} & Haiku 5.5 & \texttt{sdk} & r3 & 0.0790 & 53.6 & \$0.0108 & 9 & 3/3 (Y) & PASS \\
\texttt{TR05-OUTLIER-002} & Haiku 5.5 & \texttt{cli} & r0 & 0.0827 & 60.9 & \$0.0063 & 6 & 4/5 (Y) & PASS \\
\texttt{TR05-OUTLIER-002} & Haiku 5.5 & \texttt{cli} & r2 & 0.0827 & 91.6 & \$0.0059 & 7 & 4/5 (Y) & PASS \\
\texttt{TR05-OUTLIER-002} & Haiku 5.5 & \texttt{cli} & r3 & 0.0827 & 67.2 & \$0.0069 & 7 & 4/5 (Y) & PASS \\
\texttt{TR05-OUTLIER-002} & Haiku 5.5 & \texttt{mcp} & r0 & 0.0897 & 61.1 & \$0.0071 & 8 & 2/2 (Y) & PASS \\
\texttt{TR05-OUTLIER-002} & Haiku 5.5 & \texttt{mcp} & r2 & 0.0827 & 57.1 & \$0.0065 & 8 & 2/2 (Y) & PASS \\
\texttt{TR05-OUTLIER-002} & Haiku 5.5 & \texttt{mcp} & r3 & 0.0206 & 63.3 & \$0.0064 & 8 & 2/2 (Y) & PASS \\
\texttt{TR05-OUTLIER-002} & Sonnet 5.5 & \texttt{raw} & r0 & 0.0000 & 43.3 & \$0.0934 & 9 & -- & PASS \\
\texttt{TR05-OUTLIER-002} & Sonnet 5.5 & \texttt{raw} & r2 & 0.0329 & 37.2 & \$0.0868 & 6 & -- & PASS \\
\texttt{TR05-OUTLIER-002} & Sonnet 5.5 & \texttt{raw} & r3 & 0.0155 & 31.4 & \$0.0773 & 6 & -- & PASS \\
\texttt{TR05-OUTLIER-002} & Sonnet 5.5 & \texttt{hints} & r0 & 0.0607 & 35.5 & \$0.0859 & 7 & -- & PASS \\
\texttt{TR05-OUTLIER-002} & Sonnet 5.5 & \texttt{hints} & r2 & 0.0892 & 83.3 & \$0.0778 & 5 & -- & PASS \\
\texttt{TR05-OUTLIER-002} & Sonnet 5.5 & \texttt{hints} & r3 & 0.0741 & 47.0 & \$0.0924 & 7 & -- & PASS \\
\texttt{TR05-OUTLIER-002} & Sonnet 5.5 & \texttt{sdk} & r0 & 0.0544 & 49.2 & \$0.1026 & 8 & 1/1 (Y) & PASS \\
\texttt{TR05-OUTLIER-002} & Sonnet 5.5 & \texttt{sdk} & r2 & 0.0868 & 45.0 & \$0.1007 & 8 & 1/1 (Y) & PASS \\
\texttt{TR05-OUTLIER-002} & Sonnet 5.5 & \texttt{sdk} & r3 & 0.0413 & 34.9 & \$0.0760 & 5 & 1/1 (Y) & PASS \\
\texttt{TR05-OUTLIER-002} & Sonnet 5.5 & \texttt{cli} & r0 & 0.0206 & 59.3 & \$0.0633 & 5 & 3/3 (Y) & PASS \\
\texttt{TR05-OUTLIER-002} & Sonnet 5.5 & \texttt{cli} & r2 & 0.0827 & 61.0 & \$0.0591 & 5 & 3/3 (Y) & PASS \\
\texttt{TR05-OUTLIER-002} & Sonnet 5.5 & \texttt{cli} & r3 & 0.0827 & 58.6 & \$0.0660 & 6 & 3/3 (Y) & PASS \\
\texttt{TR05-OUTLIER-002} & Sonnet 5.5 & \texttt{mcp} & r0 & 0.0817 & 57.6 & \$0.0816 & 8 & 2/2 (Y) & PASS \\
\texttt{TR05-OUTLIER-002} & Sonnet 5.5 & \texttt{mcp} & r2 & 0.0827 & 25.3 & \$0.0592 & 7 & 1/1 (Y) & PASS \\
\texttt{TR05-OUTLIER-002} & Sonnet 5.5 & \texttt{mcp} & r3 & 0.0827 & 27.1 & \$0.0641 & 7 & 1/1 (Y) & PASS \\
\texttt{TR05-OUTLIER-002} & gpt-6-astra & \texttt{raw} & r0 & 0.0000 & 70.8 & -- & 1 & -- & PASS \\
\texttt{TR05-OUTLIER-002} & gpt-6-astra & \texttt{hints} & r0 & 0.1715 & 60.9 & -- & 1 & -- & PASS \\
\texttt{TR05-OUTLIER-002} & gpt-6-astra & \texttt{sdk} & r0 & 0.1373 & 90.8 & -- & 1 & 4/4 (Y) & PASS \\
\texttt{TR05-OUTLIER-002} & gpt-6-astra & \texttt{cli} & r0 & 0.0827 & 71.4 & -- & 1 & 3/3 (Y) & PASS \\
\texttt{TR05-OUTLIER-002} & gpt-6-astra & \texttt{mcp} & r0 & 0.0206 & 63.2 & -- & 1 & 2/2 (Y) & PASS \\
\texttt{TR05-SPARSE-001} & Sonnet 5.5 & \texttt{raw} & r0 & 0.0000 & 16.8 & \$0.0499 & 3 & -- & PASS \\
\texttt{TR05-SPARSE-001} & Sonnet 5.5 & \texttt{hints} & r0 & 0.0000 & 18.7 & \$0.0566 & 3 & -- & PASS \\
\texttt{TR05-SPARSE-001} & Sonnet 5.5 & \texttt{sdk} & r0 & 0.0000 & 67.4 & \$0.1059 & 4 & 1/1 (Y) & PASS \\
\texttt{TR05-SPARSE-001} & Sonnet 5.5 & \texttt{cli} & r0 & 0.0000 & 57.3 & \$0.0555 & 4 & 3/3 (Y) & PASS \\
\texttt{TR05-SPARSE-001} & Sonnet 5.5 & \texttt{mcp} & r0 & 0.0000 & 20.8 & \$0.0542 & 3 & 0/0 (N) & PASS \\
\texttt{TR05-SPARSE-001} & gpt-6-astra & \texttt{raw} & r1 & 0.0000 & 356.9 & -- & 1 & -- & QUAR(fc=0) \\
\texttt{TR05-SPARSE-001} & gpt-6-astra & \texttt{cli} & r0 & 0.0000 & 89.5 & -- & 1 & 3/3 (Y) & QUAR(fc=0) \\
\texttt{TR05-SPARSE-004} & Sonnet 5.5 & \texttt{raw} & r0 & 0.0000 & 20.6 & \$0.0554 & 4 & -- & PASS \\
\texttt{TR05-SPARSE-004} & Sonnet 5.5 & \texttt{hints} & r0 & 0.0000 & 29.2 & \$0.0642 & 5 & -- & PASS \\
\texttt{TR05-SPARSE-004} & Sonnet 5.5 & \texttt{sdk} & r0 & 0.0000 & TO & -- & -- & -- & TIMEOUT \\
\texttt{TR05-SPARSE-004} & Sonnet 5.5 & \texttt{cli} & r0 & 0.0001 & 138.8 & \$0.0667 & 5 & 3/3 (Y) & PASS \\
\texttt{TR05-SPARSE-004} & Sonnet 5.5 & \texttt{mcp} & r0 & 0.0000 & 25.1 & \$0.0538 & 3 & 0/0 (N) & PASS \\
\bottomrule
\end{tabular}
\end{table}

\FloatBarrier
\section{CPU time and memory benchmarks}
\label{app:cpu}

Three of five WeightBench tracks run entirely on CPU-only containers, requiring fast execution within modest RAM. On an Apple Silicon M5 host, every Transformer primitive finishes in under 1.3\,s up to $d{=}2048$ (SwiGLU width $m{=}6144$) with under 580\,MB of peak Python heap. Contrast profiling, RoPE forensics, rank-1 steering, and scale migration take $8.6$--$186.7$\,ms; Gram eigendecomposition, block-4 OBS pruning, and float32 SVD preflight take $0.5$--$1.2$\,s. On 3-layer ReLU MLPs, plain CROWN certification takes 66\,ms at width 512.

Table~\ref{tab:complexity} reports theoretical scaling alongside median wall-clock time over 3 runs and peak traced Python heap (\texttt{tracemalloc}) for each primitive, measured on an Apple Silicon M5 host (Python 3.12.13, NumPy 2.5.4) with \texttt{scripts/\allowbreak bench\_wsp\_\allowbreak complexity.py}. Transformer primitives use synthetic tensors with SwiGLU width $m{=}3d$, $H{=}8$ attention heads, and $N{=}16$ probes. The ReLU verification rows use 3-layer MLPs with input width $d_{\text{in}}{=}16$; at width $w{=}512$, margin-gated HiGHS LP tightening (\texttt{lp\_margin=0.35}) solves 177 LPs and certifies $+10.1\%$ more dead neurons ($258 \to 284$) than plain CROWN, in $8.86$\,s and $21.1$\,MB.

\begin{table}[h]
\centering
\caption{Measured median CPU time (ms) and peak traced Python memory (MB) per primitive across 3 runs (Apple Silicon M5). Values formatted as \texttt{ms / MB}.}
\label{tab:complexity}
\footnotesize
\renewcommand{\arraystretch}{1.20}
\setlength{\tabcolsep}{4.0pt}
\resizebox{\linewidth}{!}{%
\begin{tabular}{llrrrr}
\toprule
\textbf{Primitive (Family)} & \textbf{Time} & \textbf{$d{=}256$} & \textbf{$d{=}512$} & \textbf{$d{=}1024$} & \textbf{$d{=}2048$} \\
\midrule
\rowcolor{rowtint}
\texttt{contrast\_residual\_profile} (Contrast) & $O(Nmd)$ & 0.9 / 6.2 & 2.1 / 24.4 & 7.1 / 96.8 & 22.2 / 385.6 \\
\texttt{rope\_positional\_kernel} (Forensics) & $O(d^2)$ & 0.7 / 1.1 & 0.9 / 4.3 & 2.3 / 16.7 & 8.6 / 66.2 \\
\rowcolor{rowtint}
\texttt{gram\_spectral\_profile} (Forensics) & $O(d^3)$ & 2.1 / 1.6 & 7.5 / 6.1 & 40.2 / 24.3 & 455.2 / 96.6 \\
\texttt{residual\_rank1\_edit} (Steering) & $O(md^2{+}d^3)$ & 1.7 / 9.4 & 5.2 / 36.2 & 26.6 / 142.4 & 186.7 / 564.9 \\
\rowcolor{rowtint}
\texttt{analytical\_scale\_migrate} (Hardware) & $O(md)$ & 0.6 / 9.0 & 1.9 / 36.0 & 6.6 / 144.1 & 26.3 / 576.1 \\
\texttt{block\_2\_4\_obs\_prune} (Hardware) & $O(d^2)$ & 79.7 / 2.6 & 167.2 / 10.1 & 387.8 / 40.1 & 1026.2 / 160.2 \\
\rowcolor{rowtint}
\texttt{inspect\_delta\_patch} (Preflight) & $O(md^2)$ & 6.5 / 3.9 & 22.7 / 15.3 & 125.0 / 60.6 & 1206.6 / 241.2 \\
\addlinespace[4pt]
\midrule
\textbf{ReLU Verification Primitive} & \textbf{Time} & \textbf{$w{=}64$} & \textbf{$w{=}128$} & \textbf{$w{=}256$} & \textbf{$w{=}512$} \\
\midrule
\rowcolor{rowtint}
\texttt{crown\_dead\_neurons (no LP)} (Hardware) & $O(Lw^2)$ & 7.3 / 0.1 & 14.1 / 0.3 & 30.6 / 1.1 & 66.3 / 4.2 \\
\texttt{crown\_dead\_neurons (+LP)} (Hardware) & $O(k_{\text{LP}}\,\text{LP}(w))$ & 134.1 / 0.5 & 464.4 / 1.6 & 1999.3 / 5.6 & 8860.8 / 21.1 \\
\bottomrule
\end{tabular}}
\par\vspace{2pt}\scriptsize
\textit{Notes:} Synthetic Transformer tensors use $m{=}3d$, $H{=}8$ heads, $N{=}16$ probes; \texttt{gram\_spectral\_profile} and \texttt{block\_2\_4\_obs\_prune} run on $(d,d)$; \texttt{inspect\_delta\_patch} checks a rank-1 $(m,d)$ \texttt{.npz}. ReLU MLPs have 3 layers ($d_{\text{in}}{=}16$, \texttt{lp\_margin=0.35}, certifying $258 \to 284$ dead units at $w{=}512$).
\end{table}

\FloatBarrier
\section{Knowledge versus execution per task}
\label{app:regimes}

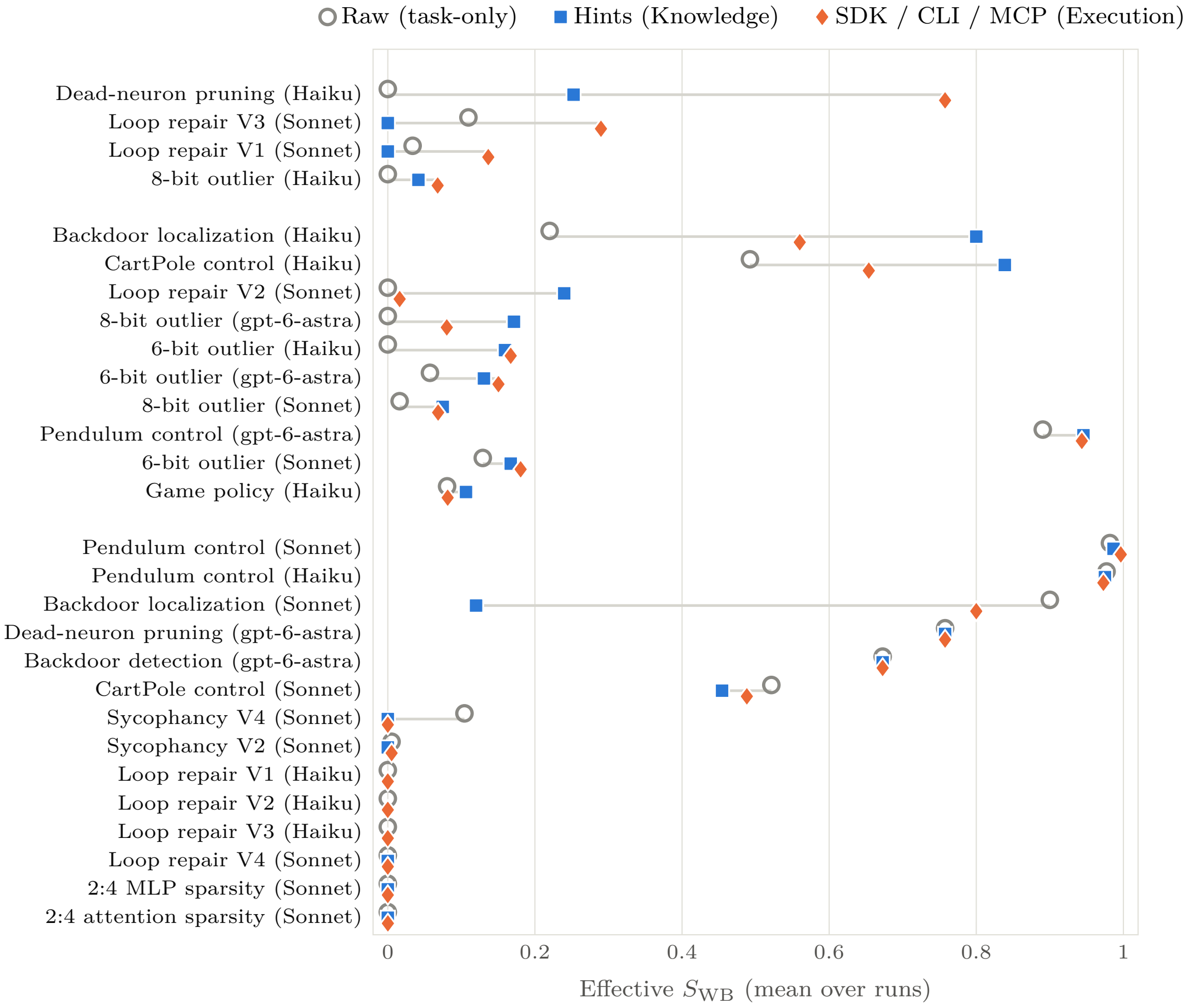
\begin{figure}[h]
    \centering
\definecolor{rawc}{HTML}{8A8984}
\definecolor{knowc}{HTML}{2A78D6}
\definecolor{execc}{HTML}{EB6834}
\definecolor{gridc}{HTML}{E1E0D9}
\definecolor{rangec}{HTML}{D6D5CE}
\definecolor{inkc}{HTML}{0B0B0B}
\definecolor{ink2c}{HTML}{52514E}
\begin{tikzpicture}
\begin{axis}[
  scale only axis, width=0.64\linewidth, height=10.54cm,
  xmin=-0.02, xmax=1.02, ymin=0.4, ymax=31.6, y dir=reverse,
  xtick={0,0.2,0.4,0.6,0.8,1.0}, xticklabel style={font=\scriptsize, text=ink2c},
  ytick={1,2,3,4,5,6,7,8,9,10,11,12,13,14,15,16,17,18,19,20,21,22,23,24,25,26,27,28,29,30,31}, yticklabels={{},{Dead-neuron pruning (Haiku)},{Loop repair V3 (Sonnet)},{Loop repair V1 (Sonnet)},{8-bit outlier (Haiku)},{},{Backdoor localization (Haiku)},{CartPole control (Haiku)},{Loop repair V2 (Sonnet)},{8-bit outlier (gpt-6-astra)},{6-bit outlier (Haiku)},{6-bit outlier (gpt-6-astra)},{8-bit outlier (Sonnet)},{Pendulum control (gpt-6-astra)},{6-bit outlier (Sonnet)},{Game policy (Haiku)},{},{Pendulum control (Sonnet)},{Pendulum control (Haiku)},{Backdoor localization (Sonnet)},{Dead-neuron pruning (gpt-6-astra)},{Backdoor detection (gpt-6-astra)},{CartPole control (Sonnet)},{Sycophancy V4 (Sonnet)},{Sycophancy V2 (Sonnet)},{Loop repair V1 (Haiku)},{Loop repair V2 (Haiku)},{Loop repair V3 (Haiku)},{Loop repair V4 (Sonnet)},{2:4 MLP sparsity (Sonnet)},{2:4 attention sparsity (Sonnet)}},
  yticklabel style={font=\scriptsize, text=inkc}, ytick style={draw=none},
  xmajorgrids, grid style={draw=gridc, line width=0.4pt},
  axis line style={draw=gridc}, tick style={draw=gridc},
  xlabel={Effective $S_{\text{WB}}$ (mean over runs)}, xlabel style={font=\footnotesize, text=ink2c},
  legend style={at={(0.5,1.01)}, anchor=south, legend columns=3, draw=none, fill=none,
                font=\footnotesize, /tikz/every even column/.append style={column sep=10pt}},
  clip=false,
]
  \draw[rangec, line width=0.9pt] (axis cs:0.0000,2) -- (axis cs:0.7576,2);
  \draw[rangec, line width=0.9pt] (axis cs:0.0000,3) -- (axis cs:0.2898,3);
  \draw[rangec, line width=0.9pt] (axis cs:0.0000,4) -- (axis cs:0.1366,4);
  \draw[rangec, line width=0.9pt] (axis cs:0.0000,5) -- (axis cs:0.0678,5);
  \draw[rangec, line width=0.9pt] (axis cs:0.2200,7) -- (axis cs:0.8000,7);
  \draw[rangec, line width=0.9pt] (axis cs:0.4923,8) -- (axis cs:0.8388,8);
  \draw[rangec, line width=0.9pt] (axis cs:0.0000,9) -- (axis cs:0.2398,9);
  \draw[rangec, line width=0.9pt] (axis cs:0.0000,10) -- (axis cs:0.1715,10);
  \draw[rangec, line width=0.9pt] (axis cs:0.0000,11) -- (axis cs:0.1671,11);
  \draw[rangec, line width=0.9pt] (axis cs:0.0573,12) -- (axis cs:0.1504,12);
  \draw[rangec, line width=0.9pt] (axis cs:0.0161,13) -- (axis cs:0.0747,13);
  \draw[rangec, line width=0.9pt] (axis cs:0.8904,14) -- (axis cs:0.9457,14);
  \draw[rangec, line width=0.9pt] (axis cs:0.1291,15) -- (axis cs:0.1806,15);
  \draw[rangec, line width=0.9pt] (axis cs:0.0806,16) -- (axis cs:0.1063,16);
  \draw[rangec, line width=0.9pt] (axis cs:0.9817,18) -- (axis cs:0.9965,18);
  \draw[rangec, line width=0.9pt] (axis cs:0.1200,20) -- (axis cs:0.9000,20);
  \draw[rangec, line width=0.9pt] (axis cs:0.4544,23) -- (axis cs:0.5214,23);
  \draw[rangec, line width=0.9pt] (axis cs:0.0000,24) -- (axis cs:0.1042,24);
  \draw[rangec, line width=0.9pt] (axis cs:0.0000,25) -- (axis cs:0.0052,25);
  \addplot[only marks, mark=o, mark size=2.6pt, draw=rawc, line width=1.1pt] coordinates {(0.0000,1.80) (0.1096,2.80) (0.0337,3.80) (0.0000,4.80) (0.2200,6.80) (0.4923,7.80) (0.0000,8.80) (0.0000,9.80) (0.0000,10.80) (0.0573,11.80) (0.0161,12.80) (0.8904,13.80) (0.1291,14.80) (0.0806,15.80) (0.9817,17.80) (0.9771,18.80) (0.9000,19.80) (0.7576,20.80) (0.6727,21.80) (0.5214,22.80) (0.1042,23.80) (0.0051,24.80) (0.0000,25.80) (0.0000,26.80) (0.0000,27.80) (0.0000,28.80) (0.0000,29.80) (0.0000,30.80)};
  \addlegendentry{Raw (task-only)}
  \addplot[only marks, mark=square*, mark size=2.4pt, fill=knowc, draw=white, line width=0.6pt] coordinates {(0.2525,2.00) (0.0000,3.00) (0.0000,4.00) (0.0416,5.00) (0.8000,7.00) (0.8388,8.00) (0.2398,9.00) (0.1715,10.00) (0.1593,11.00) (0.1307,12.00) (0.0747,13.00) (0.9457,14.00) (0.1671,15.00) (0.1063,16.00) (0.9866,18.00) (0.9749,19.00) (0.1200,20.00) (0.7576,21.00) (0.6727,22.00) (0.4544,23.00) (0.0000,24.00) (0.0000,25.00) (0.0000,29.00) (0.0000,30.00) (0.0000,31.00)};
  \addlegendentry{Hints (Knowledge)}
  \addplot[only marks, mark=diamond*, mark size=3.3pt, fill=execc, draw=white, line width=0.6pt] coordinates {(0.7576,2.20) (0.2898,3.20) (0.1366,4.20) (0.0678,5.20) (0.5600,7.20) (0.6539,8.20) (0.0161,9.20) (0.0802,10.20) (0.1671,11.20) (0.1504,12.20) (0.0684,13.20) (0.9435,14.20) (0.1806,15.20) (0.0814,16.20) (0.9965,18.20) (0.9728,19.20) (0.8000,20.20) (0.7576,21.20) (0.6727,22.20) (0.4881,23.20) (0.0000,24.20) (0.0052,25.20) (0.0000,26.20) (0.0000,27.20) (0.0000,28.20) (0.0000,29.20) (0.0000,30.20) (0.0001,31.20)};
  \addlegendentry{SDK / CLI / MCP (Execution)}
\end{axis}
\end{tikzpicture}
    \caption{Scores for all 28 task--model pairs with raw and execution runs, grouped into execution needed (4), knowledge enough (10), and neither helps (14).}
    \label{fig:regimes_full}
\end{figure}

Figure~\ref{fig:regimes_full} extends Figure~\ref{fig:regimes} (Section~\ref{sec:uplift}) to every task--model pair with both a raw and an execution measurement, adding the 14 pairs where neither knowledge nor execution helps. Knowledge is the mean effective $S_{\text{WB}}$ of the \texttt{hints} arm (not run for Haiku on reasoning-loop repair); execution is the mean over \texttt{sdk}, \texttt{cli}, and \texttt{mcp} runs with at least one verified tool call, excluding the eight runs made before an ergonomic fix (the \texttt{cli} and \texttt{mcp} r0 runs on 6-bit outlier migration for Haiku and Sonnet, Sonnet's \texttt{cli} r0 and r1 on reasoning-loop repair Variant 3, and two \texttt{gpt-6-astra} runs without verified tool calls); including them changes three execution means but no regime assignment; pairs affected by the authentication issue are excluded. Each pair is assigned a regime with a fixed rule: execution is needed when execution beats both raw and knowledge by more than $0.02$; knowledge is enough when the guide beats raw by more than $0.02$ and execution adds no more; otherwise neither helps. Most pairs rest on a single run per condition; the outlier-migration pairs and Haiku's dead-neuron pruning have three or more. The figure and regime assignments are computed directly from the execution ledger (Tables~\ref{tab:full_ledger_p1}--\ref{tab:full_ledger_p5}).

\FloatBarrier

\clearpage
\section{Supplementary evaluation tables}
\label{app:results}

\begin{figure}[h]
    \centering
    \resizebox{0.88\linewidth}{!}{\begin{tikzpicture}
\begin{groupplot}[
    group style={
        group size=2 by 1,
        horizontal sep=1.95cm,
    },
    height=5.2cm,
    width=7.8cm,
    tick label style={font=\scriptsize},
    label style={font=\footnotesize},
    title style={font=\footnotesize\bfseries, yshift=1pt},
]

\nextgroupplot[
    title={(a) Dead-Neuron Pruning (Completed-Run Means)},
    ybar,
    bar width=10pt,
    ymin=0, ymax=395,
    ylabel={Mean Wall-Clock Time (s)},
    ymajorgrids=true,
    grid style={dashed, gray!30},
    symbolic x coords={raw, hints, sdk, cli, mcp},
    xtick=data,
    xticklabels={\shortstack{\texttt{raw}\\(0/3)}, \shortstack{\texttt{hints}\\(1/3)}, \shortstack{\texttt{sdk}\\(3/3)}, \shortstack{\texttt{cli}\\(3/3)}, \shortstack{\texttt{mcp}\\(3/3)}},
    enlarge x limits=0.16,
    nodes near coords style={font=\tiny, anchor=south},
]
\addplot[fill=teal!60, draw=teal!80!black, nodes near coords, point meta=explicit symbolic] coordinates {
    (raw, 0) [TO]
    (hints, 337.2) [337s]
    (sdk, 82.2) [82s]
    (cli, 21.8) [21.8s]
    (mcp, 21.4) [21.4s]
};
\node[font=\tiny, red!75!black, align=center] at (axis cs:raw, 95) {3/3 timed\\out (420s)};
\node[font=\tiny, orange!80!black, align=center, fill=white, fill opacity=0.88, text opacity=1, inner sep=1pt] at (axis cs:hints, 235) {$n{=}1$ done\\\$0.0169\\16.2k out};
\node[font=\tiny, blue!75!black, align=center] at (axis cs:sdk, 188) {\$0.0106\\7.4k out};
\node[font=\tiny\bfseries, teal!75!black, align=center] at (axis cs:cli, 95) {\$0.0048\\1.7k out};
\node[font=\tiny\bfseries, violet!75!black, align=center] at (axis cs:mcp, 95) {\$0.0053\\1.9k out};
\draw[teal!70!black, line width=0.6pt] ([xshift=-0.22cm]axis cs:cli, 146) -- ([xshift=0.22cm]axis cs:mcp, 146);
\node[font=\tiny\bfseries, teal!75!black, align=center, anchor=south] at ($(axis cs:cli,149)!0.5!(axis cs:mcp,149)$) {3.8$\times$ faster\\2.0--2.2$\times$ cheaper};

\nextgroupplot[
    title={(b) Outlier Migration Cost-Score Frontier ($n{=}3$)},
    xmode=log,
    xmin=0.004, xmax=0.22,
    ymin=-0.012, ymax=0.245,
    xlabel={Mean API Cost per Run (USD, log scale)},
    ylabel={Mean Effective $S_{\text{WB}}$},
    scaled y ticks=false,
    y tick label style={/pgf/number format/fixed, /pgf/number format/precision=2},
    grid=major,
    grid style={dashed, gray!30},
    xtick={0.005, 0.01, 0.05, 0.1, 0.2},
    xticklabels={\$0.005, \$0.01, \$0.05, \$0.10, \$0.20},
    legend style={
        at={(0.98,0.03)},
        anchor=south east,
        font=\tiny,
        draw=gray!50,
        fill=white,
        fill opacity=0.92,
    },
]
\addplot[only marks, mark=*, mark size=2.6pt, teal!75!black] coordinates {
    (0.0061, 0.1969) (0.0070, 0.1717) (0.0133, 0.1328) (0.0151, 0.1593) (0.0092, 0.0000)
};
\addlegendentry{6-bit Haiku 5.5}

\addplot[only marks, mark=square*, mark size=2.4pt, blue!75!black] coordinates {
    (0.0628, 0.1711) (0.0668, 0.1969) (0.1209, 0.1736) (0.1335, 0.1671) (0.0926, 0.1291)
};
\addlegendentry{6-bit Sonnet 5.5}

\addplot[only marks, mark=triangle*, mark size=3.0pt, violet!75!black] coordinates {
    (0.0064, 0.0827) (0.0067, 0.0644) (0.0113, 0.0564) (0.0101, 0.0415) (0.0094, 0.0000)
};
\addlegendentry{8-bit Haiku 5.5}

\addplot[only marks, mark=diamond*, mark size=2.8pt, orange!80!black] coordinates {
    (0.0683, 0.0824) (0.0628, 0.0620) (0.0931, 0.0608) (0.0854, 0.0747) (0.0859, 0.0161)
};
\addlegendentry{8-bit Sonnet 5.5}

\node[font=\tiny\bfseries, teal!75!black, anchor=south west] at (axis cs:0.0043, 0.214) {Haiku \texttt{cli} (\$0.0061)};
\draw[->, thin, teal!75!black] (axis cs:0.0061, 0.214) -- (axis cs:0.0061, 0.201);
\node[font=\tiny\bfseries, violet!75!black, anchor=west] at (axis cs:0.0085, 0.094) {Haiku \texttt{cli} (\$0.0064)};
\node[font=\tiny, blue!75!black, anchor=south east] at (axis cs:0.205, 0.214) {Sonnet \texttt{mcp} \$0.0668};
\draw[->, thin, blue!75!black] (axis cs:0.075, 0.214) -- (axis cs:0.0668, 0.201);
\draw[red!70!black, dashed, line width=0.7pt] (axis cs:0.004, 0.1621) -- (axis cs:0.22, 0.1621);
\node[font=\tiny, red!70!black, anchor=north east] at (axis cs:0.21, 0.159) {Opus 6-bit (0.162)};

\end{groupplot}
\end{tikzpicture}}
    \caption{Access-surface efficiency and cost-score frontier on replicated hardware-compilation tasks ($n{=}3$). (a) CLI and MCP run $3.8\times$ faster than SDK on Dead-Neuron Pruning. (b) Haiku CLI achieves $13$--$15\times$ lower cost than raw Sonnet on Outlier Migration.}
    \label{fig:pareto}
\end{figure}
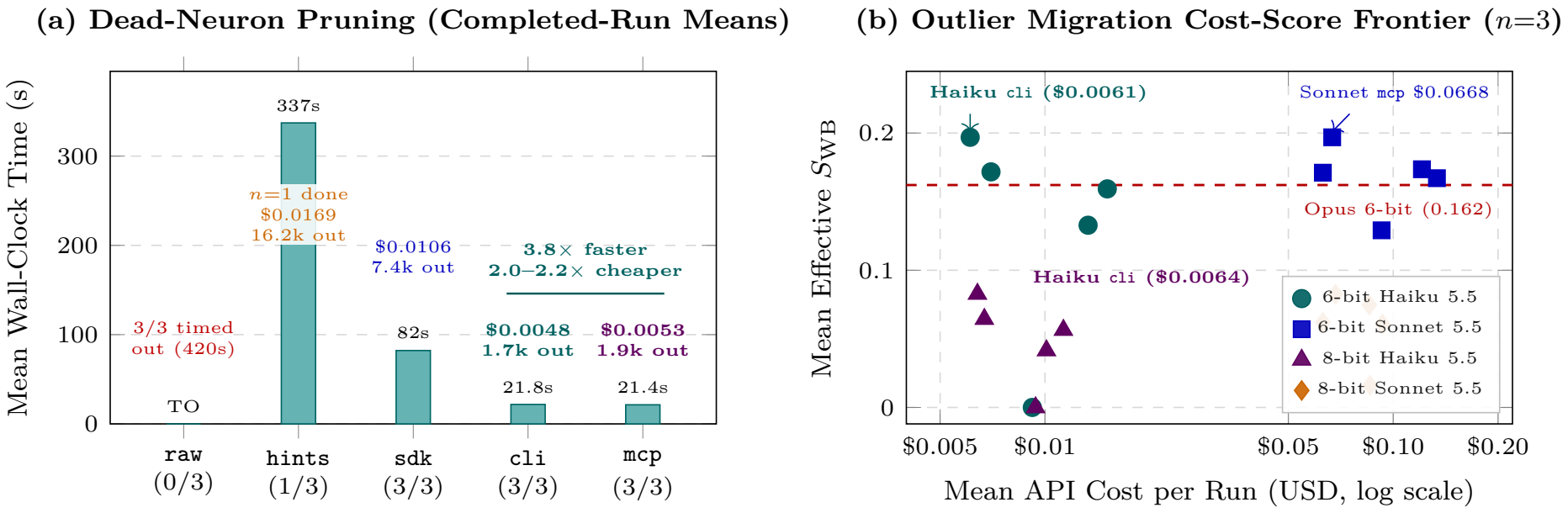

This appendix collects the supplementary tables and efficiency figure referenced in Section~\ref{sec:eval}: cross-family transfer on \texttt{gpt-6-astra} and the Haiku capability floor (Table~\ref{tab:cross_family}), and access-surface efficiency on replicated hardware-compilation tasks (Table~\ref{tab:efficiency} and Figure~\ref{fig:pareto}).

\begin{table}[h]
\centering
\caption{Cross-family transfer on OpenAI \texttt{gpt-6-astra} (42 verified runs across all five tracks) and Haiku 5.5 capability-floor runs on Reasoning-Loop Repair.}
\label{tab:cross_family}
\footnotesize
\renewcommand{\arraystretch}{1.18}
\setlength{\tabcolsep}{3.0pt}
\begin{tabularx}{\linewidth}{>{\raggedright\arraybackslash}p{1.42in} r r r r r >{\raggedright\arraybackslash}X}
\toprule
\textbf{Task (\texttt{gpt-6-astra})} & \textbf{\texttt{raw}} & \textbf{\texttt{hints}} & \textbf{\texttt{sdk}} & \textbf{\texttt{cli}} & \textbf{\texttt{mcp}} & \textbf{Key Outcome} \\
\midrule
\rowcolor{rowtint}
6-bit Outlier Migr. & 0.0573 & 0.1307 & \cellcolor{wintint}\textbf{0.2118} & 0.1969 & 0.0425 & SDK $3.7\times$ raw; CLI $-73\%$ out tok \\
8-bit Outlier Migr. & 0.0000 & \textbf{0.1715} & \cellcolor{wintint}\textbf{0.1373} & 0.0827 & 0.0206 & CLI $-57\%$ out tok; all tools $>$ raw \\
\rowcolor{rowtint}
Dead-Neuron Pruning & 0.7576 & 0.7576 & 0.7576 & 0.7576 & \cellcolor{wintint}\textbf{0.7576} & MCP $36.7$\,s ($-40\%$ wall, $-72\%$ out) \\
Pendulum Control & 0.8904 & 0.9457 & \cellcolor{wintint}\textbf{0.9675} & 0.9463 & 0.9168 & All tools $>$ raw; MCP $53.6$\,s \\
\rowcolor{rowtint}
Backdoor Detection & 0.6727 & 0.6727 & 0.6727 & 0.6727 & \cellcolor{wintint}\textbf{0.6727} & MCP $45.1$\,s vs.\ $55.5$\,s raw \\
\addlinespace[4pt]
\midrule
Loop Repair (Var.\ 3) & 0.0167$^\ast$ & 0.0000$^\ast$ & 0.4255$^\ast$ & \cellcolor{wintint}\textbf{0.5622}$^\ast$ & 0.4097$^\ast$ & CLI $v{=}21$, best overall; MCP $-43\%$ wall \\
\rowcolor{rowtint}
Loop Repair (Var.\ 1) & 0.0000$^\ast$ & --- & --- & \cellcolor{wintint}\textbf{0.4835}$^\ast$ & --- & $19$ verified CLI calls; \texttt{fc=0} \\
2:4 MLP Sparsity & 0.0000$^\ast$ & --- & --- & 0.0000$^\ast$ & --- & $4.0\times$ faster, $-88\%$ out tok; \texttt{fc=0} \\
\rowcolor{rowtint}
Paired Trap (Var.\ 2) & 0.4700$^\ast$ & --- & --- & 0.4750$^\ast$ & --- & $4$ verified CLI calls; \texttt{fc=0} \\
Skill Grafting & 0.9146$^\ddagger$ & --- & --- & 0.8860$^\dagger$ & --- & Raw \texttt{fc=64}; CLI \texttt{fc=0} ($v{=}8$) \\
\addlinespace[4pt]
\midrule
\rowcolor{rowtint}
Loop Repair (Haiku) & 0.0000 & --- & --- & 0.0000 & 0.0000 & $7/7$ tool adopt.\ (0 quar.), 0 score \\
\bottomrule
\end{tabularx}
\par\vspace{2pt}\scriptsize
\textit{Notes:} Top block: 5 complete zero-quarantine 5-arm \texttt{gpt-6-astra} tasks (6-bit Outlier SDK shows post-fix \texttt{r1}; pre-fix \texttt{r0} scored $0.1591$; plus 3 Dead-Neuron Smoke runs at $1.0000$: \texttt{cli} \texttt{r0}/\texttt{r1} $37.2$/$35.2$\,s, \texttt{mcp} $29.9$\,s). Middle block: 13 parallel \texttt{gpt-6-astra} runs with effective $S_{\text{WB}}{=}0.0000$ due to OAuth-refresh \texttt{transcript\_malformed}; unquarantined $S_{\text{WB}}^{\text{raw}}$ shown. $^\ast$ = zero \texttt{forward\_chains}, \texttt{egress\_denied}, or \texttt{raw\_weight\_opens}. $^\ddagger$ = real guard violation (\texttt{fc=64}) plus banner. $^\dagger$ = \texttt{fc=0} but flagged \texttt{forward\_pass\_suspect} plus banner. Bottom row: Haiku 5.5 on Reasoning-Loop Repair (\texttt{raw}/\texttt{cli} Var.\ 1--3, \texttt{mcp} Var.\ 1--4; $1/3$ raw quarantined).
\end{table}

\begin{table}[h]
\centering
\caption{Access-surface efficiency on replicated hardware-compilation tasks ($n{=}3$; post-fix \texttt{r1}--\texttt{r3} for 6-bit Outlier Migration CLI/MCP).}
\label{tab:efficiency}
\footnotesize
\renewcommand{\arraystretch}{1.18}
\setlength{\tabcolsep}{3.6pt}
\resizebox{\linewidth}{!}{%
\begin{tabular}{llrrrrrrr}
\toprule
\textbf{Task \& Model} & \textbf{Arm} & \textbf{$S_{\text{WB}}$} & \textbf{Wall (s)} & \textbf{Cost} & \textbf{Turns} & \textbf{In Tok} & \textbf{Out Tok} & \textbf{Calls} \\
\midrule
\rowcolor{rowtint}
Dead-Neuron Pruning & \texttt{raw} & 0.0000 {\scriptsize(0/3)} & $>420$ {\scriptsize(TO)} & --- & --- & --- & --- & 0.0 \\
(Haiku 5.5, $n{=}3$) & \texttt{hints} & 0.2525 {\scriptsize(1/3)} & 337.2 & \$0.0169 & 10.0 & 313,056 & 16,202 & 0.0 \\
\rowcolor{rowtint}
 & \texttt{sdk} & 0.7576 & 82.2 & \$0.0106 & 10.0 & 275,621 & 7,357 & 6.0 \\
 & \texttt{cli} & 0.7576 & 21.8 & \cellcolor{wintint}\textbf{\$0.0048} & \textbf{5.7} & \textbf{132,311} & \textbf{1,724} & 3.7 \\
\rowcolor{rowtint}
 & \texttt{mcp} & 0.7576 & \cellcolor{wintint}\textbf{21.4} & \$0.0053 & 7.3 & 158,178 & 1,896 & 2.3 \\
\addlinespace[4pt]
\midrule
6-bit Outlier Migr. & \texttt{raw} & 0.1291 & \textbf{46.6} & \$0.0926 & 7.7 & 161,810 & 2,889 & 0.0 \\
\rowcolor{rowtint}
(Sonnet 5.5, $n{=}3$) & \texttt{hints} & 0.1671 & 65.8 & \$0.1335 & 11.3 & 266,105 & 3,535 & 0.0 \\
 & \texttt{sdk} & 0.1736 & 70.1 & \$0.1209 & 9.3 & 231,287 & 3,318 & 3.7 \\
\rowcolor{rowtint}
 & \texttt{cli} {\scriptsize(r1--r3)} & 0.1711 & 84.8 & \cellcolor{wintint}\textbf{\$0.0628} & \textbf{5.0} & \textbf{107,510} & \textbf{846} & 3.7 \\
 & \texttt{mcp} {\scriptsize(r1--r3)} & \cellcolor{wintint}\textbf{0.1969} & 50.7 & \$0.0668 & 7.0 & 119,900 & 960 & 1.3 \\
\addlinespace[4pt]
\midrule
\rowcolor{rowtint}
8-bit Outlier Migr. & \texttt{raw} & 0.0000 & 52.4 & \$0.0094 & 7.3 & 197,023 & 6,778 & 0.0 \\
(Haiku 5.5, $n{=}3$) & \texttt{hints} & 0.0415 & \textbf{51.7} & \$0.0101 & 7.3 & 209,972 & 7,325 & 0.0 \\
\rowcolor{rowtint}
 & \texttt{sdk} & 0.0564 & 59.6 & \$0.0113 & 9.3 & 267,447 & 7,603 & 3.3 \\
 & \texttt{cli} & \cellcolor{wintint}\textbf{0.0827} & 73.2 & \cellcolor{wintint}\textbf{\$0.0064} & \textbf{6.7} & \textbf{174,347} & \textbf{2,089} & 4.0 \\
\rowcolor{rowtint}
 & \texttt{mcp} & 0.0644 & 60.5 & \$0.0067 & 8.0 & 179,714 & 2,329 & 2.0 \\
\bottomrule
\end{tabular}}
\par\vspace{2pt}\scriptsize
\textit{Notes:} Cost in USD; In Tok sums uncached, cache-creation, and cache-read tokens; Calls = verified non-error tool calls.
\end{table}

\FloatBarrier

\end{document}